\documentclass{article}

\usepackage[T1]{fontenc}
\usepackage{graphicx}
\usepackage{booktabs}
\usepackage{array}
\usepackage{multirow}
\usepackage{hyperref}

\providecommand{\paperversion}{arxiv}
\newif\ifarxiv
\newcommand{\paperversionicml}{icml}
\ifx\paperversion\paperversionicml\arxivfalse\else\arxivtrue\fi
\ifarxiv
\usepackage[preprint]{icml2027}
\else
\usepackage{icml2027}
\fi

\usepackage{amsmath}
\usepackage{amssymb}
\usepackage{amsthm}
\usepackage{tikz}
\usepackage[most]{tcolorbox}  %
\usetikzlibrary{positioning,arrows.meta,fit,backgrounds,calc}
\usepackage{placeins}
\usepackage[normalem]{ulem}

\begin{document}

\twocolumn[
  \icmltitle{HARVEST: Harnessing Analogical Rescue from Verified Experience for Self-Training Language Agents}

  \icmlsetsymbol{equal}{*}

  \begin{icmlauthorlist}
    \icmlauthor{Ning Wang}{equal,cornell}
    \icmlauthor{Zhengxin Zhang}{equal,cornell}
    \icmlauthor{Maosen Tang}{equal,cornell}
    \icmlauthor{Sainyam Galhotra}{cornell}
    \icmlauthor{Claire Cardie}{cornell}
  \end{icmlauthorlist}

  \icmlaffiliation{cornell}{Cornell University}

  \icmlcorrespondingauthor{Ning Wang}{nw366@cornell.edu}
  \icmlcorrespondingauthor{Zhengxin Zhang}{zz865@cornell.edu}
  \icmlcorrespondingauthor{Maosen Tang}{mt872@cornell.edu}

  \vskip 0.3in
]

\ifarxiv
\printAffiliationsAndNotice{\icmlEqualContribution}
\else
\printAffiliationsAndNotice{}
\fi

\begin{abstract}
Self-training improves a language agent by fine-tuning it on its own trajectories. Questions that the agent fails to solve provide no verified trajectories for self-training. Existing methods obtain verified trajectories for these questions through additional guidance derived from the agent's failed trajectories. However, deriving guidance from failed trajectories faces two challenges: where a trajectory fails and how to correct it. We introduce HARVEST, a self-training framework that guides the agent on each failed question by analogy to similar situations in its verified trajectories on other questions. In each iteration, the agent first attempts the unsolved training questions without guidance. For the questions that it still fails, HARVEST performs analogical rescue: at every step, it guides the agent with actions retrieved from its verified trajectories on other questions, according to the similarity of the question, the previous action, and the previous observation. We retain the guided trajectories that pass verification and remove the guidance before training. The agent is then trained on these trajectories together with the verified trajectories of its attempts. We evaluate HARVEST on five benchmarks with three models. Compared with the strongest baseline for each setting, HARVEST raises average pass@1 by $4.9$, $3.7$, $2.3$, $4.9$, and $0.4$ percentage points, {pass@2 by $6.2$, $4.3$, $2.4$, $3.8$, and $0.7$ points,} and pass@3 by $6.3$, $3.9$, $1.9$, $2.5$, and $0.9$ points on \mbox{ToolQA-D}, ToolQA, MATH, FinQA, and BIRD, while reducing training compute by 88\%.
\end{abstract}

\section{Introduction}
\label{sec:intro}

Large language models (LLMs) are increasingly used as agents that reason and interact with tools \citep{schick2023toolformer,qin2024toolllm}, for example in tool use \citep{chen2025toolevo,zhuang2023toolqa}, mathematical reasoning \citep{hendrycks2021math,gou2024tora}, financial question answering \citep{chen2021finqa}, and text-to-SQL \citep{li2023bird,lei2025spider2}. These interactions produce trajectories of reasoning, actions, and observations \citep{yao2023react,chen2023fireact,zeng2024agenttuning,chen2024agentflan}. Fine-tuning on verified trajectories can improve agent capabilities \citep{singh2024restem,zhang2026earlyexperience,ge2026internalizing,liu2026srpo,ibrahim2025ftrag,wang2024nat,dou2024rerest,zhang2024qst,wang2026harp,zhang2026stopd}, but collecting such trajectories is costly. Self-training reduces this cost: the agent generates its own trajectories, keeps the verified ones, whose final answers are correct, and iteratively fine-tunes on them \citep{singh2024restem,xi2025agentgym}. However, questions that the agent fails to solve provide no verified trajectories for self-training.

\begin{figure*}[t]
\centering
\input{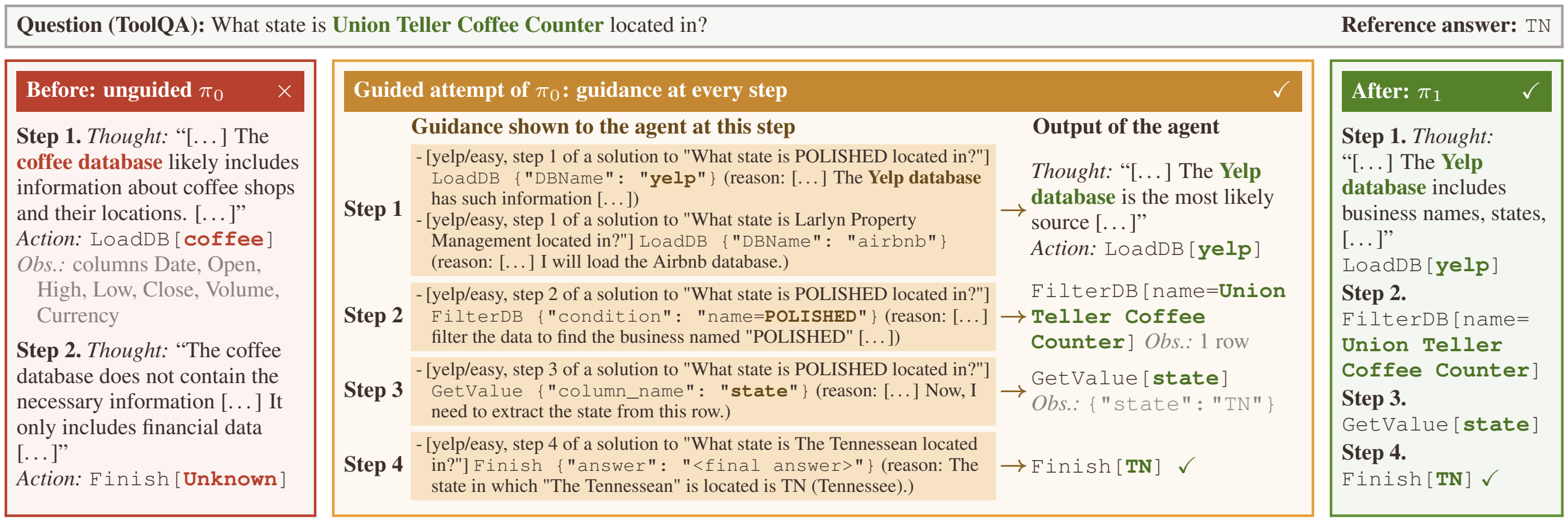}
\caption{An example on ToolQA with Qwen3-4B: a sample of the untrained agent $\pi_0$ (left), its guided attempt (middle), and the trained agent $\pi_1$ without guidance (right). {The middle panel shows the retrieved transitions as the agent sees them, and [\ldots] marks a cut.}}
\label{fig:case}
\end{figure*}

Prior work obtains verified trajectories for these questions through additional guidance derived from the agent's failed trajectories \citep{dou2024rerest,liu2026srpo,ge2026internalizing,ibrahim2025ftrag}, from the reference answer \citep{chen2026nurl}, or from a stronger model \citep{yan2025luffy}. However, deriving guidance from a failed trajectory faces two challenges. The first is where the trajectory fails: the method must locate the error, yet models often cannot do so \citep{tyen2024findingerrors}. The second is how to correct it: a failed trajectory shows which actions did not work, so the correction has to be inferred by the agent itself. Besides, guidance from outside the agent has other limits: a hint from the reference answer points to the target, not to the actions that reach it, and a stronger model is not always available.
Different questions may require similar actions in similar  situations. By retrieving relevant actions from verified trajectories at each step, the agent can generate new trajectories for questions it fails to solve in its attempts. These motivate obtaining the step-level guidance from the agent's own verified trajectories instead of only as training data or as in-context examples \mbox{\citep{sarukkai2025selfgen}}. We show a real example in Figure~\ref{fig:case}.

We introduce \textbf{H}arnessing \textbf{A}nalogical \textbf{R}escue from \textbf{V}erified \textbf{E}xperience for \textbf{S}elf-\textbf{T}raining (HARVEST), a self-training framework that guides the agent on each failed question by analogy to similar situations in its verified trajectories on other questions. HARVEST proceeds in iterations, each starting from the agent and the unsolved questions left by the previous one. In each iteration, the current agent first attempts the unsolved training questions without guidance. HARVEST then applies analogical rescue to the questions that remain unsolved (the residuals). At each step, it retrieves actions from verified trajectories on other questions based on the similarity of the questions, previous actions, and previous observations.  We retain the
guided trajectories that pass verification and remove the guidance (the rescue set). We combine the rescue set with the verified trajectories of its attempts to train the agent. The trained agent and the residuals are passed to the next iteration.

We evaluate HARVEST on \mbox{ToolQA-D} \citep{chen2025toolevo}, ToolQA \citep{zhuang2023toolqa}, MATH \citep{hendrycks2021math}, FinQA \citep{chen2021finqa}, and BIRD \citep{li2023bird} using Qwen3-8B \citep{yang2025qwen3}, Llama-3.1-8B-Instruct \citep{grattafiori2024llama3}, and Qwen3-4B-Instruct-2507. Compared with the strongest baseline for each setting, HARVEST raises average pass@1 by $4.9$, $3.7$, $2.3$, $4.9$, and $0.4$ percentage points, {average pass@2 by $6.2$, $4.3$, $2.4$, $3.8$, and $0.7$ points,} and average pass@3 by $6.3$, $3.9$, $1.9$, $2.5$, and $0.9$ points on \mbox{ToolQA-D}, ToolQA, MATH, FinQA, and BIRD, respectively. In total, HARVEST saves 88\% of the training compute of these baselines. We further show that HARVEST is robust to its similarity model or the number of transitions. We demonstrate the importance of both training data sources. Removing the rescue set lowers average {pass@1, pass@2, and pass@3 by 5.1, 5.8, and 5.8 points}, respectively, while removing the verified trajectories of its attempts lowers them by {5.4, 4.3, and 3.7 points}. Together, these results show that HARVEST enables efficient self-training of language agents through analogical rescue from their own verified experience.

\section{Related Work}
\label{sec:related}

\begin{figure*}[t]
\centering
\input{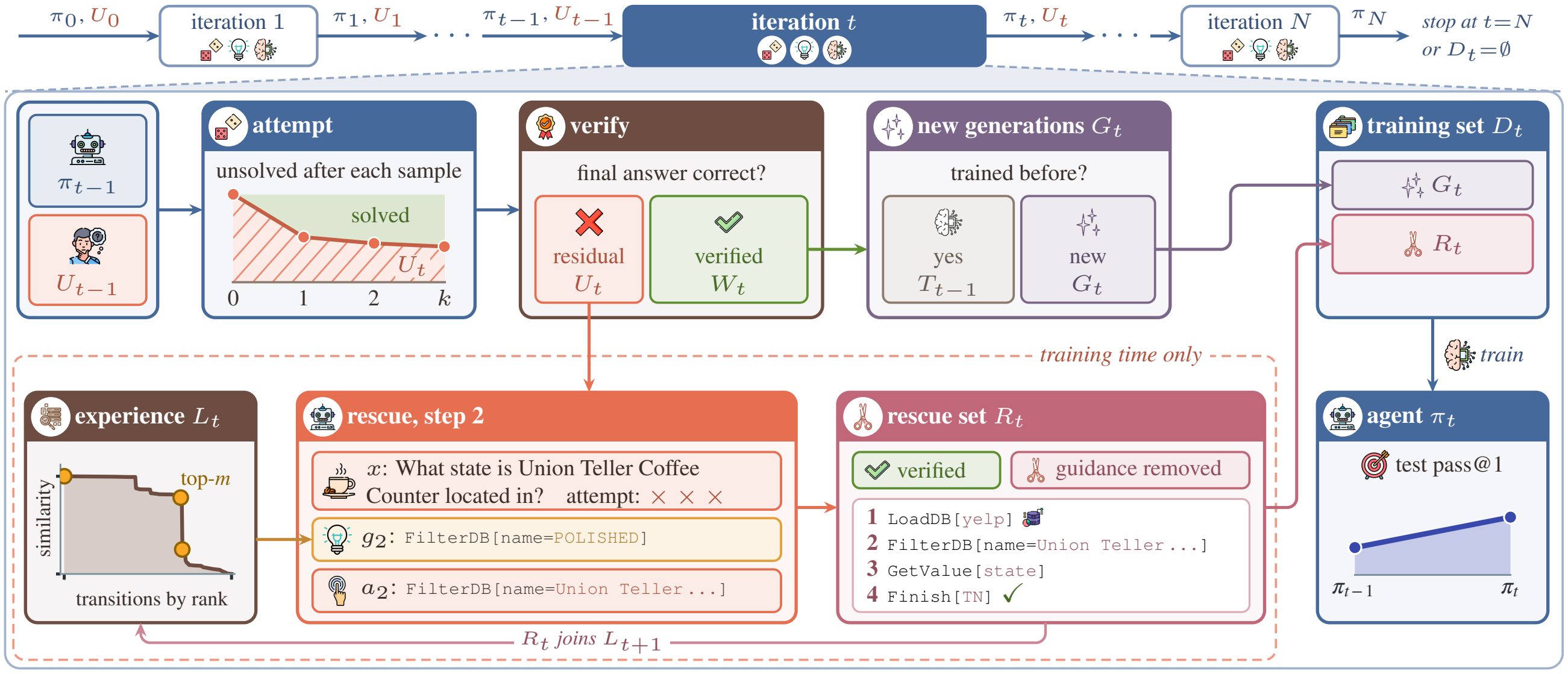}
\caption{Overview of HARVEST: the $N$ iterations (top) and iteration $t$ (bottom), with analogical rescue, used at training time only, in the dashed box (example of Figure~\ref{fig:case}).}
\label{fig:overview}
\end{figure*}

\paragraph{Self-training and guidance for failed questions.}
Training on verified model outputs is a common basis for iterative self-improvement:
ReST-EM \citep{singh2024restem} alternates generation, binary-reward filtering, and supervised fine-tuning,
and iterative training also applies to agents whose trajectories include environment interactions
\citep{aksitov2023restreact,xi2025agentgym}.
Several methods obtain verified trajectories for failed questions from the failed trajectories themselves
\citep{liu2026srpo,ge2026internalizing}. For example, Re-ReST \citep{dou2024rerest} trains a reflector that
repairs failed trajectories, and RAG-FT \citep{ibrahim2025ftrag} writes hints from failed trajectories and
retrieves them for each question.
Failed trajectories also serve as supervision \citep{wang2024nat,zhang2026earlyexperience,yuan2025agentr}.
Training-time guidance is also studied in reinforcement learning with verifiable rewards:
NuRL \citep{chen2026nurl} generates hints from reference answers for failed questions,
LUFFY \citep{yan2025luffy} adds reasoning demonstrations from a stronger model,
and other methods schedule, learn, or reuse hints \citep{zhang2026scafgrpo,xia2026hill,deng2026hipo}.
HARVEST shares the generate--verify--train loop of self-training and differs in the source of guidance:
it retrieves step-level actions from the agent's own verified trajectories on other questions, keeps the
guided trajectories that pass verification, and removes the guidance before training.

\paragraph{Retrieval from experience.}
Agents can also reuse experience through context and memory \citep{wang2026apr}, as verbal reflections
\citep{shinn2023reflexion}, extracted insights and strategies
(\citealp{zhao2024expel,ouyang2026reasoningbank}; \mbox{\citealp{xie2026edge}}; \citealp{wang2026slearl}), or retrieved exemplars and
workflows \citep{zheng2024synapse,wang2024awm}.
At the step level, TRAD \citep{zhou2024trad} matches thoughts to select demonstrations with neighboring context,
and \citet{sarukkai2025selfgen} show that an agent's own verified trajectories can serve as
effective in-context examples.
HARVEST uses retrieval during analogical rescue at training time, drawing on actions from the agent's own verified
trajectories on other questions. The guidance is removed from training inputs, and evaluation uses
the trained agent without guidance. Retrieved actions therefore supply supervision
for updating the agent, while inference-time memory methods supply context for subsequent decisions.

\section{Problem Definition}
\label{sec:problem}

We study self-training of a language agent that follows the ReAct loop \citep{yao2023react}. Given a question $x$, an agent $\pi$ acts in steps. At step $i$, it generates a thought and an action from the history of the previous steps,
\[
a_i\sim\pi(\cdot\mid h_i),\qquad h_i=(x,a_1,o_1,\dots,a_{i-1},o_{i-1}),
\]
where $a_i$ denotes the thought together with the action, and the environment executes the action and returns an observation $o_i$. The loop ends when the action gives a final answer, and its steps form a \emph{trajectory} $\tau=(x,a_1,o_1,\dots,a_n,o_n)$.

Let $\mathcal{X}$ be the set of training questions, where each question $x$ has a reference answer $y^\star(x)$. A verifier $V(x,\tau)\in\{0,1\}$ compares the final answer of $\tau$ with $y^\star(x)$, and $\tau$ is \emph{verified} if $V(x,\tau)=1$. Self-training starts from an untrained agent $\pi_0$ and trains it only on verified trajectories. The goal is an agent $\pi$ that solves the most questions, that is, one that maximizes $\mathbb{E}_{x}\,\mathbb{E}_{\tau\sim\pi}\left[V(x,\tau)\right]$ over unseen questions $x$.

\section{Method}
\label{sec:method}

HARVEST proceeds in iterations, as shown in Figure~\ref{fig:overview} and summarized in Algorithm~\ref{alg:harvest}. In each iteration, the agent first attempts the unsolved training questions. For the questions that it still fails, we introduce analogical rescue in Section~\ref{sec:harness}, which guides the agent with its actions in similar situations on other questions. We then describe how the agent is trained on the verified guided trajectories and the verified trajectories of its attempts in Section~\ref{sec:loop}.

\begin{algorithm}[t]
\caption{HARVEST.}
\label{alg:harvest}
\renewcommand{\algorithmicrequire}{\textbf{Input:}}
\renewcommand{\algorithmicensure}{\textbf{Output:}}
\renewcommand{\algorithmiccomment}[1]{\hfill$\triangleright$~#1}
\setboolean{ALC@noend}{true}
\begin{algorithmic}[1]
\REQUIRE Agent $\pi_0$, training questions $\mathcal{X}$, verifier $V$, samples per question $k_t$, iterations $N$
\ENSURE Trained agent $\pi_N$
\STATE Initialize the residual $U_0\gets\mathcal{X}$, the verified experience $L_0\gets\emptyset$, and the rescue set $R_0\gets\emptyset$
\FOR{iteration $t=1,\dots,N$}
    \STATE \textit{Attempt:} $\pi_{t-1}$ samples up to $k_t$ trajectories for each question in $U_{t-1}$ without guidance and keeps the verified ones as $W_t$
    \STATE \textit{Residual:} remove the questions that the attempt solves, \mbox{$U_t\gets U_{t-1}\setminus Q(W_t)$}
    \STATE \textit{Verified experience:} add the previous rescue set and $W_t$, \mbox{$L_t\gets L_{t-1}\cup R_{t-1}\cup W_t$} 
    \STATE \textit{Analogical rescue:} $\pi_{t-1}$ makes one guided attempt for each question in $U_t$ with guidance from $L_t$ and keeps verified ones without the guidance as $R_t$ 
    \STATE \textit{Training set:} join $R_t$ with the new generations, \mbox{$D_t\gets G_t\cup R_t$} 
    \STATE \textbf{if} $D_t=\emptyset$ \textbf{then return} $\pi_{t-1}$
    \STATE \textit{Training:} train $\pi_{t-1}$ on $D_t$ to obtain $\pi_t$
\ENDFOR
\STATE \textbf{return} $\pi_N$
\end{algorithmic}
\end{algorithm}

\subsection{Analogical Rescue}
\label{sec:harness}

\emph{Analogical rescue} obtains verified trajectories for the \emph{residual} $U_t$, the set of training questions that the agent $\pi_{t-1}$ has not yet solved without guidance in iteration $t$. The agent first makes an \emph{attempt} on $U_{t-1}$: for each question $x$, it samples trajectories $\tau\sim\pi_{t-1}(\cdot\mid x)$ without guidance until one is verified or $k_t$ are sampled. With $\tau_x$ the last sample of question $x$, the verified trajectories form the set
\begin{equation}
W_t=\left\{\tau_x\;\middle|\;x\in U_{t-1},\;V(x,\tau_x)=1\right\},
\label{eq:attempt}
\end{equation}
and the questions without one form $U_t$. For each question in $U_t$, the agent then makes one \emph{guided attempt}, in which it sees at every step how it acted in the most similar situations on other questions. These situations come from the \emph{verified experience} $L_t$, the set of the agent's verified trajectories.

At step $i$ of the guided attempt of a question $x\in U_t$, we retrieve from the trajectories in $L_t$ the steps that the agent took in the most similar situations on other questions. The \emph{situation} of a step consists of the question, the previous action, and the previous observation, and the similarity of two situations is the average cosine similarity of these three fields under a similarity model. The \emph{guidance} $g_i$ consists of the $m$ most similar unique steps, each given as a \emph{transition}, that is, {its question together with the thought and the action taken in it}. The agent generates its action with the guidance,
\[
a_i\sim\pi_{t-1}(\cdot\mid h_i,g_i),
\]
and the environment returns the observation $o_i$. The guided attempt gives the \emph{guided trajectory} $\tilde\tau_x$, which also holds the guidance $g_1,\dots,g_n$.

We remove the guidance from the guided trajectory and write $\sigma(\tilde\tau_x)=(x,a_1,o_1,\dots,a_n,o_n)$. If $\tilde\tau_x$ is verified, $\sigma(\tilde\tau_x)$ is thus a verified trajectory without guidance, which we call a \emph{rescue}. The rescues of the residual form the \emph{rescue set}
\begin{equation}
R_t=\left\{\sigma(\tilde\tau_x)\;\middle|\;x\in U_t,\;V(x,\tilde\tau_x)=1\right\}.
\label{eq:rescue}
\end{equation}

\subsection{Training Across Iterations}
\label{sec:loop}

After analogical rescue, HARVEST trains the agent on the rescue set together with verified trajectories of the attempt, and the trained agent repeats the attempt and analogical rescue in the next iteration.

The rescue set covers only residual questions, and its trajectories are generated with guidance. Training on it alone can change behaviors that the agent already performs correctly. The training set $D_t$ therefore adds the \emph{new generations} $G_t$, the verified trajectories of the attempt whose questions are in no earlier training set:
\begin{equation}
D_t=G_t\cup R_t,\qquad G_t=\left\{\tau_x\in W_t\;\middle|\;x\notin T_{t-1}\right\},
\label{eq:trainset}
\end{equation}
where $T_{t-1}=Q(D_1\cup\dots\cup D_{t-1})$ and $Q(D)$ denotes the questions of a set $D$ of trajectories. Training continues from $\pi_{t-1}$ on $D_t$ and gives $\pi_t$.

The trained agent $\pi_t$ then starts iteration $t+1$ on the residual $U_t$. In every iteration, the residual loses the questions that the attempt solves, $U_t=U_{t-1}\setminus Q(W_t)$ with $U_0=\mathcal{X}$, and the verified experience receives $W_t$ and the rescue set of the previous iteration,
\begin{equation}
L_t=L_{t-1}\cup R_{t-1}\cup W_t,
\label{eq:library}
\end{equation}
with $L_0=R_0=\emptyset$, and keeps only the most recent trajectory of each question. HARVEST stops after $N$ iterations, or earlier if $D_t$ is empty.

\section{Experimental Setup}
\label{sec:setup}

We use the same agent, prompts, action budget, and evaluation for HARVEST and all baselines.

\begin{table*}[!t]
\centering
\caption{Main results: accuracy (\%) with sampled decoding, mean$\,\pm\,$standard deviation over three training seeds (sampling seeds for Null). A dagger ($^{\dagger}$) marks a result of training seed 0 only. Bold and underlined values indicate the best and second-best results in each column for each model.}
\label{tab:main}
\vspace{1pt}
\scriptsize
\setlength{\tabcolsep}{1.5pt}
\renewcommand{\arraystretch}{1.0}
\begin{tabular*}{\textwidth}{@{\extracolsep{\fill}}cl*{15}{c}@{}}
\toprule
 & & \multicolumn{3}{c}{ToolQA-D} & \multicolumn{3}{c}{ToolQA} & \multicolumn{3}{c}{MATH} & \multicolumn{3}{c}{FinQA} & \multicolumn{3}{c}{BIRD} \\
\cmidrule(lr){3-5}\cmidrule(lr){6-8}\cmidrule(lr){9-11}\cmidrule(lr){12-14}\cmidrule(l){15-17}
 & & pass@1 & pass@2 & pass@3 & pass@1 & pass@2 & pass@3 & pass@1 & pass@2 & pass@3 & pass@1 & pass@2 & pass@3 & pass@1 & pass@2 & pass@3 \\
\midrule
 \multirow{9}{*}{\rotatebox[origin=c]{90}{Qwen3-8B}} & Null & 40.5{\fontsize{5.5}{6.5}\selectfont$\pm$0.1} & 44.9{\fontsize{5.5}{6.5}\selectfont$\pm$0.0} & 47.1{\fontsize{5.5}{6.5}\selectfont$\pm$0.1} & 62.4{\fontsize{5.5}{6.5}\selectfont$\pm$0.4} & 66.5{\fontsize{5.5}{6.5}\selectfont$\pm$0.4} & 68.5{\fontsize{5.5}{6.5}\selectfont$\pm$0.6} & 43.9{\fontsize{5.5}{6.5}\selectfont$\pm$0.2} & 51.2{\fontsize{5.5}{6.5}\selectfont$\pm$0.2} & 55.2{\fontsize{5.5}{6.5}\selectfont$\pm$0.3} & 65.3{\fontsize{5.5}{6.5}\selectfont$\pm$0.8} & 74.7{\fontsize{5.5}{6.5}\selectfont$\pm$0.6} & 78.7{\fontsize{5.5}{6.5}\selectfont$\pm$0.5} & 51.9{\fontsize{5.5}{6.5}\selectfont$\pm$0.5} & 58.6{\fontsize{5.5}{6.5}\selectfont$\pm$0.3} & 61.8{\fontsize{5.5}{6.5}\selectfont$\pm$0.3} \\
  & EE-SR & 44.9{\fontsize{5.5}{6.5}\selectfont$\pm$0.6} & 50.7{\fontsize{5.5}{6.5}\selectfont$\pm$0.7} & 53.4{\fontsize{5.5}{6.5}\selectfont$\pm$0.6} & 66.2{\fontsize{5.5}{6.5}\selectfont$\pm$0.2} & 71.0{\fontsize{5.5}{6.5}\selectfont$\pm$0.2} & 73.1{\fontsize{5.5}{6.5}\selectfont$\pm$0.2} & 48.3{\fontsize{5.5}{6.5}\selectfont$\pm$0.7} & 59.2{\fontsize{5.5}{6.5}\selectfont$\pm$1.7} & 64.7{\fontsize{5.5}{6.5}\selectfont$\pm$1.8} & 69.2{\fontsize{5.5}{6.5}\selectfont$\pm$1.9} & 77.4{\fontsize{5.5}{6.5}\selectfont$\pm$0.9} & \underline{80.7}{\fontsize{5.5}{6.5}\selectfont$\pm$0.7} & 53.7{\fontsize{5.5}{6.5}\selectfont$\pm$0.3} & 60.2{\fontsize{5.5}{6.5}\selectfont$\pm$0.5} & 63.3{\fontsize{5.5}{6.5}\selectfont$\pm$0.5} \\
  & ReST-EM & \underline{46.2}{\fontsize{5.5}{6.5}\selectfont$\pm$0.3} & 49.8{\fontsize{5.5}{6.5}\selectfont$\pm$0.4} & 51.7{\fontsize{5.5}{6.5}\selectfont$\pm$0.3} & \underline{69.2}{\fontsize{5.5}{6.5}\selectfont$\pm$0.3} & 72.2{\fontsize{5.5}{6.5}\selectfont$\pm$0.3} & 73.5{\fontsize{5.5}{6.5}\selectfont$\pm$0.4} & \underline{52.8}{\fontsize{5.5}{6.5}\selectfont$\pm$0.2} & \underline{60.2}{\fontsize{5.5}{6.5}\selectfont$\pm$0.6} & 63.9{\fontsize{5.5}{6.5}\selectfont$\pm$0.5} & 70.3{\fontsize{5.5}{6.5}\selectfont$\pm$0.6} & 76.5{\fontsize{5.5}{6.5}\selectfont$\pm$0.2} & 79.0{\fontsize{5.5}{6.5}\selectfont$\pm$0.4} & 53.7{\fontsize{5.5}{6.5}\selectfont$\pm$0.7} & 59.0{\fontsize{5.5}{6.5}\selectfont$\pm$0.9} & 61.7{\fontsize{5.5}{6.5}\selectfont$\pm$0.9} \\
  & CD & 46.0$^{\dagger}$ & \underline{51.1}$^{\dagger}$ & \underline{53.7}$^{\dagger}$ & 69.0$^{\dagger}$ & \underline{73.5}$^{\dagger}$ & \underline{75.5}$^{\dagger}$ & 47.9$^{\dagger}$ & 55.4$^{\dagger}$ & 59.0$^{\dagger}$ & \textbf{72.3}$^{\dagger}$ & \underline{78.4}$^{\dagger}$ & \underline{80.7}$^{\dagger}$ & \underline{55.1}$^{\dagger}$ & \underline{61.8}$^{\dagger}$ & \underline{64.7}$^{\dagger}$ \\
  & SRPO & 38.7{\fontsize{5.5}{6.5}\selectfont$\pm$1.0} & 46.6{\fontsize{5.5}{6.5}\selectfont$\pm$1.1} & 50.4{\fontsize{5.5}{6.5}\selectfont$\pm$1.0} & 58.1{\fontsize{5.5}{6.5}\selectfont$\pm$1.8} & 66.2{\fontsize{5.5}{6.5}\selectfont$\pm$1.3} & 70.0{\fontsize{5.5}{6.5}\selectfont$\pm$1.4} & 47.4{\fontsize{5.5}{6.5}\selectfont$\pm$2.1} & 59.0{\fontsize{5.5}{6.5}\selectfont$\pm$2.3} & \underline{64.8}{\fontsize{5.5}{6.5}\selectfont$\pm$2.4} & 65.3{\fontsize{5.5}{6.5}\selectfont$\pm$1.5} & 75.6{\fontsize{5.5}{6.5}\selectfont$\pm$2.0} & 79.6{\fontsize{5.5}{6.5}\selectfont$\pm$2.0} & 46.1{\fontsize{5.5}{6.5}\selectfont$\pm$0.8} & 57.5{\fontsize{5.5}{6.5}\selectfont$\pm$0.6} & 63.0{\fontsize{5.5}{6.5}\selectfont$\pm$0.3} \\
  & RAG-FT & 42.6{\fontsize{5.5}{6.5}\selectfont$\pm$0.3} & 46.5{\fontsize{5.5}{6.5}\selectfont$\pm$0.3} & 48.4{\fontsize{5.5}{6.5}\selectfont$\pm$0.5} & 64.0{\fontsize{5.5}{6.5}\selectfont$\pm$0.6} & 68.1{\fontsize{5.5}{6.5}\selectfont$\pm$0.8} & 70.0{\fontsize{5.5}{6.5}\selectfont$\pm$0.7} & 45.6{\fontsize{5.5}{6.5}\selectfont$\pm$0.9} & 53.4{\fontsize{5.5}{6.5}\selectfont$\pm$1.1} & 57.7{\fontsize{5.5}{6.5}\selectfont$\pm$1.2} & 67.9{\fontsize{5.5}{6.5}\selectfont$\pm$1.3} & 75.7{\fontsize{5.5}{6.5}\selectfont$\pm$1.3} & 78.8{\fontsize{5.5}{6.5}\selectfont$\pm$1.7} & 53.7{\fontsize{5.5}{6.5}\selectfont$\pm$0.4} & 60.1{\fontsize{5.5}{6.5}\selectfont$\pm$0.3} & 63.1{\fontsize{5.5}{6.5}\selectfont$\pm$0.3} \\
  & NAT & 41.9{\fontsize{5.5}{6.5}\selectfont$\pm$0.3} & 45.8{\fontsize{5.5}{6.5}\selectfont$\pm$0.3} & 47.6{\fontsize{5.5}{6.5}\selectfont$\pm$0.3} & 63.4{\fontsize{5.5}{6.5}\selectfont$\pm$0.1} & 67.0{\fontsize{5.5}{6.5}\selectfont$\pm$0.3} & 68.6{\fontsize{5.5}{6.5}\selectfont$\pm$0.6} & 44.0{\fontsize{5.5}{6.5}\selectfont$\pm$0.5} & 50.7{\fontsize{5.5}{6.5}\selectfont$\pm$0.6} & 54.4{\fontsize{5.5}{6.5}\selectfont$\pm$0.7} & 64.7{\fontsize{5.5}{6.5}\selectfont$\pm$0.9} & 73.9{\fontsize{5.5}{6.5}\selectfont$\pm$1.0} & 77.6{\fontsize{5.5}{6.5}\selectfont$\pm$0.9} & 52.1{\fontsize{5.5}{6.5}\selectfont$\pm$0.3} & 58.3{\fontsize{5.5}{6.5}\selectfont$\pm$0.4} & 61.2{\fontsize{5.5}{6.5}\selectfont$\pm$0.7} \\
  & Re-ReST & 44.5{\fontsize{5.5}{6.5}\selectfont$\pm$0.1} & 48.8{\fontsize{5.5}{6.5}\selectfont$\pm$0.2} & 51.0{\fontsize{5.5}{6.5}\selectfont$\pm$0.2} & 65.7{\fontsize{5.5}{6.5}\selectfont$\pm$0.8} & 69.5{\fontsize{5.5}{6.5}\selectfont$\pm$0.7} & 71.2{\fontsize{5.5}{6.5}\selectfont$\pm$0.7} & 51.4{\fontsize{5.5}{6.5}\selectfont$\pm$1.5} & 59.8{\fontsize{5.5}{6.5}\selectfont$\pm$1.7} & 64.6{\fontsize{5.5}{6.5}\selectfont$\pm$2.3} & 69.2{\fontsize{5.5}{6.5}\selectfont$\pm$0.9} & 77.1{\fontsize{5.5}{6.5}\selectfont$\pm$0.5} & 80.1{\fontsize{5.5}{6.5}\selectfont$\pm$0.3} & 54.5{\fontsize{5.5}{6.5}\selectfont$\pm$0.2} & 60.7{\fontsize{5.5}{6.5}\selectfont$\pm$0.3} & 63.7{\fontsize{5.5}{6.5}\selectfont$\pm$0.5} \\
  & \textbf{HARVEST} & \textbf{52.4}{\fontsize{5.5}{6.5}\selectfont$\pm$1.0} & \textbf{59.0}{\fontsize{5.5}{6.5}\selectfont$\pm$1.3} & \textbf{61.8}{\fontsize{5.5}{6.5}\selectfont$\pm$1.3} & \textbf{73.7}{\fontsize{5.5}{6.5}\selectfont$\pm$0.4} & \textbf{79.0}{\fontsize{5.5}{6.5}\selectfont$\pm$0.0} & \textbf{80.7}{\fontsize{5.5}{6.5}\selectfont$\pm$0.1} & \textbf{56.5}{\fontsize{5.5}{6.5}\selectfont$\pm$0.4} & \textbf{66.2}{\fontsize{5.5}{6.5}\selectfont$\pm$0.7} & \textbf{70.5}{\fontsize{5.5}{6.5}\selectfont$\pm$0.6} & \underline{71.7}{\fontsize{5.5}{6.5}\selectfont$\pm$0.6} & \textbf{78.8}{\fontsize{5.5}{6.5}\selectfont$\pm$0.3} & \textbf{81.5}{\fontsize{5.5}{6.5}\selectfont$\pm$0.4} & \textbf{55.3}{\fontsize{5.5}{6.5}\selectfont$\pm$0.7} & \textbf{62.6}{\fontsize{5.5}{6.5}\selectfont$\pm$0.8} & \textbf{66.1}{\fontsize{5.5}{6.5}\selectfont$\pm$0.6} \\
\midrule
 \multirow{9}{*}{\rotatebox[origin=c]{90}{Llama-3.1-8B}} & Null & 28.1{\fontsize{5.5}{6.5}\selectfont$\pm$0.1} & 35.2{\fontsize{5.5}{6.5}\selectfont$\pm$0.2} & 39.0{\fontsize{5.5}{6.5}\selectfont$\pm$0.2} & 49.9{\fontsize{5.5}{6.5}\selectfont$\pm$0.5} & 57.0{\fontsize{5.5}{6.5}\selectfont$\pm$0.3} & 60.5{\fontsize{5.5}{6.5}\selectfont$\pm$0.1} & 23.7{\fontsize{5.5}{6.5}\selectfont$\pm$0.7} & 32.9{\fontsize{5.5}{6.5}\selectfont$\pm$0.7} & 38.6{\fontsize{5.5}{6.5}\selectfont$\pm$0.5} & 14.4{\fontsize{5.5}{6.5}\selectfont$\pm$0.2} & 25.4{\fontsize{5.5}{6.5}\selectfont$\pm$0.3} & 33.9{\fontsize{5.5}{6.5}\selectfont$\pm$0.2} & 37.3{\fontsize{5.5}{6.5}\selectfont$\pm$0.1} & 50.3{\fontsize{5.5}{6.5}\selectfont$\pm$0.4} & 56.9{\fontsize{5.5}{6.5}\selectfont$\pm$0.5} \\
  & EE-SR & 36.6{\fontsize{5.5}{6.5}\selectfont$\pm$0.9} & 45.4{\fontsize{5.5}{6.5}\selectfont$\pm$1.0} & 49.5{\fontsize{5.5}{6.5}\selectfont$\pm$0.9} & 53.2{\fontsize{5.5}{6.5}\selectfont$\pm$0.2} & 60.8{\fontsize{5.5}{6.5}\selectfont$\pm$0.5} & 63.8{\fontsize{5.5}{6.5}\selectfont$\pm$0.8} & 26.9{\fontsize{5.5}{6.5}\selectfont$\pm$0.6} & 37.2{\fontsize{5.5}{6.5}\selectfont$\pm$0.7} & 42.9{\fontsize{5.5}{6.5}\selectfont$\pm$1.1} & 33.0{\fontsize{5.5}{6.5}\selectfont$\pm$2.1} & 50.0{\fontsize{5.5}{6.5}\selectfont$\pm$2.4} & 60.1{\fontsize{5.5}{6.5}\selectfont$\pm$2.2} & 41.9{\fontsize{5.5}{6.5}\selectfont$\pm$0.9} & 53.9{\fontsize{5.5}{6.5}\selectfont$\pm$0.6} & 59.6{\fontsize{5.5}{6.5}\selectfont$\pm$0.4} \\
  & ReST-EM & 44.6{\fontsize{5.5}{6.5}\selectfont$\pm$0.5} & 49.9{\fontsize{5.5}{6.5}\selectfont$\pm$0.7} & 52.3{\fontsize{5.5}{6.5}\selectfont$\pm$0.7} & 63.3{\fontsize{5.5}{6.5}\selectfont$\pm$0.6} & 68.6{\fontsize{5.5}{6.5}\selectfont$\pm$0.4} & 71.1{\fontsize{5.5}{6.5}\selectfont$\pm$0.4} & 28.7{\fontsize{5.5}{6.5}\selectfont$\pm$0.9} & 37.8{\fontsize{5.5}{6.5}\selectfont$\pm$1.0} & 42.6{\fontsize{5.5}{6.5}\selectfont$\pm$1.2} & 44.2{\fontsize{5.5}{6.5}\selectfont$\pm$2.3} & 61.2{\fontsize{5.5}{6.5}\selectfont$\pm$2.0} & 69.8{\fontsize{5.5}{6.5}\selectfont$\pm$1.6} & \textbf{46.8}{\fontsize{5.5}{6.5}\selectfont$\pm$0.6} & \textbf{57.4}{\fontsize{5.5}{6.5}\selectfont$\pm$0.5} & \textbf{62.4}{\fontsize{5.5}{6.5}\selectfont$\pm$0.5} \\
  & CD & \underline{44.9}$^{\dagger}$ & \underline{50.8}$^{\dagger}$ & \underline{53.7}$^{\dagger}$ & \underline{64.8}$^{\dagger}$ & \underline{70.7}$^{\dagger}$ & \underline{73.3}$^{\dagger}$ & 28.5$^{\dagger}$ & 38.3$^{\dagger}$ & 44.2$^{\dagger}$ & 35.7$^{\dagger}$ & 54.0$^{\dagger}$ & 64.5$^{\dagger}$ & 44.0$^{\dagger}$ & 55.0$^{\dagger}$ & 60.4$^{\dagger}$ \\
  & SRPO & 39.9{\fontsize{5.5}{6.5}\selectfont$\pm$1.3} & 47.4{\fontsize{5.5}{6.5}\selectfont$\pm$0.3} & 50.6{\fontsize{5.5}{6.5}\selectfont$\pm$0.1} & 54.3{\fontsize{5.5}{6.5}\selectfont$\pm$1.7} & 64.2{\fontsize{5.5}{6.5}\selectfont$\pm$1.3} & 68.4{\fontsize{5.5}{6.5}\selectfont$\pm$1.1} & 27.8{\fontsize{5.5}{6.5}\selectfont$\pm$1.2} & 37.1{\fontsize{5.5}{6.5}\selectfont$\pm$1.5} & 42.1{\fontsize{5.5}{6.5}\selectfont$\pm$2.0} & \underline{49.5}{\fontsize{5.5}{6.5}\selectfont$\pm$1.1} & \underline{66.0}{\fontsize{5.5}{6.5}\selectfont$\pm$0.3} & \underline{73.4}{\fontsize{5.5}{6.5}\selectfont$\pm$0.6} & 42.7{\fontsize{5.5}{6.5}\selectfont$\pm$1.2} & 54.9{\fontsize{5.5}{6.5}\selectfont$\pm$1.2} & 60.8{\fontsize{5.5}{6.5}\selectfont$\pm$1.2} \\
  & RAG-FT & 35.2{\fontsize{5.5}{6.5}\selectfont$\pm$0.9} & 41.7{\fontsize{5.5}{6.5}\selectfont$\pm$1.0} & 45.0{\fontsize{5.5}{6.5}\selectfont$\pm$1.0} & 55.8{\fontsize{5.5}{6.5}\selectfont$\pm$0.7} & 61.7{\fontsize{5.5}{6.5}\selectfont$\pm$0.5} & 64.6{\fontsize{5.5}{6.5}\selectfont$\pm$0.5} & 26.7{\fontsize{5.5}{6.5}\selectfont$\pm$0.8} & 35.7{\fontsize{5.5}{6.5}\selectfont$\pm$1.4} & 40.7{\fontsize{5.5}{6.5}\selectfont$\pm$1.4} & 27.6{\fontsize{5.5}{6.5}\selectfont$\pm$1.8} & 44.2{\fontsize{5.5}{6.5}\selectfont$\pm$1.9} & 55.1{\fontsize{5.5}{6.5}\selectfont$\pm$1.7} & 42.2{\fontsize{5.5}{6.5}\selectfont$\pm$0.8} & 54.3{\fontsize{5.5}{6.5}\selectfont$\pm$0.5} & 60.0{\fontsize{5.5}{6.5}\selectfont$\pm$0.4} \\
  & NAT & 33.3{\fontsize{5.5}{6.5}\selectfont$\pm$0.3} & 40.0{\fontsize{5.5}{6.5}\selectfont$\pm$0.3} & 43.5{\fontsize{5.5}{6.5}\selectfont$\pm$0.5} & 54.2{\fontsize{5.5}{6.5}\selectfont$\pm$0.3} & 60.5{\fontsize{5.5}{6.5}\selectfont$\pm$0.2} & 63.4{\fontsize{5.5}{6.5}\selectfont$\pm$0.5} & 25.0{\fontsize{5.5}{6.5}\selectfont$\pm$0.4} & 35.1{\fontsize{5.5}{6.5}\selectfont$\pm$1.1} & 40.6{\fontsize{5.5}{6.5}\selectfont$\pm$1.5} & 19.6{\fontsize{5.5}{6.5}\selectfont$\pm$1.5} & 33.4{\fontsize{5.5}{6.5}\selectfont$\pm$2.4} & 43.2{\fontsize{5.5}{6.5}\selectfont$\pm$3.1} & 40.5{\fontsize{5.5}{6.5}\selectfont$\pm$1.0} & 52.9{\fontsize{5.5}{6.5}\selectfont$\pm$0.9} & 59.1{\fontsize{5.5}{6.5}\selectfont$\pm$1.0} \\
  & Re-ReST & 40.6{\fontsize{5.5}{6.5}\selectfont$\pm$0.4} & 47.2{\fontsize{5.5}{6.5}\selectfont$\pm$0.4} & 50.1{\fontsize{5.5}{6.5}\selectfont$\pm$0.4} & 59.1{\fontsize{5.5}{6.5}\selectfont$\pm$0.7} & 65.5{\fontsize{5.5}{6.5}\selectfont$\pm$0.8} & 68.9{\fontsize{5.5}{6.5}\selectfont$\pm$0.8} & \underline{29.3}{\fontsize{5.5}{6.5}\selectfont$\pm$0.9} & \underline{39.2}{\fontsize{5.5}{6.5}\selectfont$\pm$1.1} & \textbf{44.6}{\fontsize{5.5}{6.5}\selectfont$\pm$1.4} & 34.3{\fontsize{5.5}{6.5}\selectfont$\pm$1.5} & 51.6{\fontsize{5.5}{6.5}\selectfont$\pm$2.0} & 61.5{\fontsize{5.5}{6.5}\selectfont$\pm$2.1} & 44.6{\fontsize{5.5}{6.5}\selectfont$\pm$0.2} & 56.2{\fontsize{5.5}{6.5}\selectfont$\pm$0.3} & 61.6{\fontsize{5.5}{6.5}\selectfont$\pm$0.7} \\
  & \textbf{HARVEST} & \textbf{47.8}{\fontsize{5.5}{6.5}\selectfont$\pm$0.9} & \textbf{54.3}{\fontsize{5.5}{6.5}\selectfont$\pm$1.0} & \textbf{56.9}{\fontsize{5.5}{6.5}\selectfont$\pm$0.9} & \textbf{69.0}{\fontsize{5.5}{6.5}\selectfont$\pm$0.8} & \textbf{75.7}{\fontsize{5.5}{6.5}\selectfont$\pm$0.1} & \textbf{78.2}{\fontsize{5.5}{6.5}\selectfont$\pm$0.2} & \textbf{30.3}{\fontsize{5.5}{6.5}\selectfont$\pm$1.4} & \textbf{39.6}{\fontsize{5.5}{6.5}\selectfont$\pm$1.2} & \underline{44.5}{\fontsize{5.5}{6.5}\selectfont$\pm$0.8} & \textbf{64.3}{\fontsize{5.5}{6.5}\selectfont$\pm$0.9} & \textbf{76.6}{\fontsize{5.5}{6.5}\selectfont$\pm$0.8} & \textbf{80.9}{\fontsize{5.5}{6.5}\selectfont$\pm$0.9} & \underline{46.3}{\fontsize{5.5}{6.5}\selectfont$\pm$0.9} & \underline{57.0}{\fontsize{5.5}{6.5}\selectfont$\pm$1.0} & \underline{62.0}{\fontsize{5.5}{6.5}\selectfont$\pm$1.3} \\
\midrule
 \multirow{9}{*}{\rotatebox[origin=c]{90}{Qwen3-4B}} & Null & 40.1{\fontsize{5.5}{6.5}\selectfont$\pm$0.1} & 43.5{\fontsize{5.5}{6.5}\selectfont$\pm$0.2} & 45.2{\fontsize{5.5}{6.5}\selectfont$\pm$0.1} & 60.4{\fontsize{5.5}{6.5}\selectfont$\pm$0.1} & 63.7{\fontsize{5.5}{6.5}\selectfont$\pm$0.0} & 65.2{\fontsize{5.5}{6.5}\selectfont$\pm$0.2} & 56.0{\fontsize{5.5}{6.5}\selectfont$\pm$0.5} & 64.5{\fontsize{5.5}{6.5}\selectfont$\pm$0.9} & 67.6{\fontsize{5.5}{6.5}\selectfont$\pm$1.1} & 74.4{\fontsize{5.5}{6.5}\selectfont$\pm$0.5} & 78.8{\fontsize{5.5}{6.5}\selectfont$\pm$0.3} & 80.6{\fontsize{5.5}{6.5}\selectfont$\pm$0.4} & 51.0{\fontsize{5.5}{6.5}\selectfont$\pm$0.4} & 58.6{\fontsize{5.5}{6.5}\selectfont$\pm$0.3} & 62.1{\fontsize{5.5}{6.5}\selectfont$\pm$0.1} \\
  & EE-SR & 45.2{\fontsize{5.5}{6.5}\selectfont$\pm$0.4} & 49.0{\fontsize{5.5}{6.5}\selectfont$\pm$0.3} & 50.9{\fontsize{5.5}{6.5}\selectfont$\pm$0.3} & 63.0{\fontsize{5.5}{6.5}\selectfont$\pm$0.3} & 66.6{\fontsize{5.5}{6.5}\selectfont$\pm$0.2} & 68.0{\fontsize{5.5}{6.5}\selectfont$\pm$0.4} & 54.9{\fontsize{5.5}{6.5}\selectfont$\pm$0.3} & 66.2{\fontsize{5.5}{6.5}\selectfont$\pm$1.1} & 71.3{\fontsize{5.5}{6.5}\selectfont$\pm$1.9} & 75.3{\fontsize{5.5}{6.5}\selectfont$\pm$0.6} & 79.7{\fontsize{5.5}{6.5}\selectfont$\pm$0.5} & 81.5{\fontsize{5.5}{6.5}\selectfont$\pm$0.9} & 54.0{\fontsize{5.5}{6.5}\selectfont$\pm$0.4} & 60.7{\fontsize{5.5}{6.5}\selectfont$\pm$0.3} & 63.9{\fontsize{5.5}{6.5}\selectfont$\pm$0.2} \\
  & ReST-EM & 45.4{\fontsize{5.5}{6.5}\selectfont$\pm$0.2} & 48.0{\fontsize{5.5}{6.5}\selectfont$\pm$0.3} & 49.3{\fontsize{5.5}{6.5}\selectfont$\pm$0.3} & 63.5{\fontsize{5.5}{6.5}\selectfont$\pm$0.1} & 66.3{\fontsize{5.5}{6.5}\selectfont$\pm$0.3} & 67.6{\fontsize{5.5}{6.5}\selectfont$\pm$0.5} & 63.6{\fontsize{5.5}{6.5}\selectfont$\pm$1.3} & 70.7{\fontsize{5.5}{6.5}\selectfont$\pm$1.7} & 73.9{\fontsize{5.5}{6.5}\selectfont$\pm$1.7} & \underline{76.3}{\fontsize{5.5}{6.5}\selectfont$\pm$0.3} & 79.8{\fontsize{5.5}{6.5}\selectfont$\pm$0.2} & 81.2{\fontsize{5.5}{6.5}\selectfont$\pm$0.3} & 55.0{\fontsize{5.5}{6.5}\selectfont$\pm$0.4} & 60.2{\fontsize{5.5}{6.5}\selectfont$\pm$0.4} & 62.7{\fontsize{5.5}{6.5}\selectfont$\pm$0.5} \\
  & CD & \underline{46.4}$^{\dagger}$ & \underline{50.1}$^{\dagger}$ & \underline{52.1}$^{\dagger}$ & \underline{65.6}$^{\dagger}$ & \underline{69.6}$^{\dagger}$ & \underline{71.7}$^{\dagger}$ & 63.7$^{\dagger}$ & \underline{73.1}$^{\dagger}$ & \textbf{76.6}$^{\dagger}$ & 75.3$^{\dagger}$ & 80.0$^{\dagger}$ & 81.6$^{\dagger}$ & 54.4$^{\dagger}$ & 60.9$^{\dagger}$ & 63.4$^{\dagger}$ \\
  & SRPO & 33.7{\fontsize{5.5}{6.5}\selectfont$\pm$0.8} & 44.4{\fontsize{5.5}{6.5}\selectfont$\pm$0.8} & 49.4{\fontsize{5.5}{6.5}\selectfont$\pm$0.7} & 43.0{\fontsize{5.5}{6.5}\selectfont$\pm$2.1} & 56.4{\fontsize{5.5}{6.5}\selectfont$\pm$2.6} & 62.8{\fontsize{5.5}{6.5}\selectfont$\pm$2.7} & 60.4{\fontsize{5.5}{6.5}\selectfont$\pm$0.5} & 71.5{\fontsize{5.5}{6.5}\selectfont$\pm$0.6} & \underline{75.9}{\fontsize{5.5}{6.5}\selectfont$\pm$0.8} & 71.9{\fontsize{5.5}{6.5}\selectfont$\pm$0.5} & \underline{80.1}{\fontsize{5.5}{6.5}\selectfont$\pm$0.4} & \textbf{83.0}{\fontsize{5.5}{6.5}\selectfont$\pm$0.5} & 44.6{\fontsize{5.5}{6.5}\selectfont$\pm$0.2} & 57.8{\fontsize{5.5}{6.5}\selectfont$\pm$0.4} & 64.1{\fontsize{5.5}{6.5}\selectfont$\pm$0.6} \\
  & RAG-FT & 43.5{\fontsize{5.5}{6.5}\selectfont$\pm$0.4} & 46.6{\fontsize{5.5}{6.5}\selectfont$\pm$0.4} & 48.2{\fontsize{5.5}{6.5}\selectfont$\pm$0.4} & 61.8{\fontsize{5.5}{6.5}\selectfont$\pm$0.5} & 64.8{\fontsize{5.5}{6.5}\selectfont$\pm$0.6} & 66.0{\fontsize{5.5}{6.5}\selectfont$\pm$0.7} & 58.8{\fontsize{5.5}{6.5}\selectfont$\pm$0.5} & 65.6{\fontsize{5.5}{6.5}\selectfont$\pm$1.2} & 68.6{\fontsize{5.5}{6.5}\selectfont$\pm$1.5} & 75.3{\fontsize{5.5}{6.5}\selectfont$\pm$0.2} & 79.5{\fontsize{5.5}{6.5}\selectfont$\pm$0.5} & 81.2{\fontsize{5.5}{6.5}\selectfont$\pm$0.6} & 53.5{\fontsize{5.5}{6.5}\selectfont$\pm$0.2} & 59.8{\fontsize{5.5}{6.5}\selectfont$\pm$0.5} & 62.8{\fontsize{5.5}{6.5}\selectfont$\pm$0.7} \\
  & NAT & 40.8{\fontsize{5.5}{6.5}\selectfont$\pm$0.2} & 43.8{\fontsize{5.5}{6.5}\selectfont$\pm$0.2} & 45.4{\fontsize{5.5}{6.5}\selectfont$\pm$0.2} & 60.6{\fontsize{5.5}{6.5}\selectfont$\pm$0.3} & 63.5{\fontsize{5.5}{6.5}\selectfont$\pm$0.2} & 64.9{\fontsize{5.5}{6.5}\selectfont$\pm$0.2} & 55.8{\fontsize{5.5}{6.5}\selectfont$\pm$1.4} & 63.2{\fontsize{5.5}{6.5}\selectfont$\pm$1.4} & 66.5{\fontsize{5.5}{6.5}\selectfont$\pm$1.2} & 74.6{\fontsize{5.5}{6.5}\selectfont$\pm$0.6} & 78.7{\fontsize{5.5}{6.5}\selectfont$\pm$0.4} & 80.4{\fontsize{5.5}{6.5}\selectfont$\pm$0.5} & 51.3{\fontsize{5.5}{6.5}\selectfont$\pm$0.1} & 58.2{\fontsize{5.5}{6.5}\selectfont$\pm$0.3} & 61.5{\fontsize{5.5}{6.5}\selectfont$\pm$0.2} \\
  & Re-ReST & 45.6{\fontsize{5.5}{6.5}\selectfont$\pm$0.4} & 48.6{\fontsize{5.5}{6.5}\selectfont$\pm$0.3} & 50.2{\fontsize{5.5}{6.5}\selectfont$\pm$0.4} & 62.9{\fontsize{5.5}{6.5}\selectfont$\pm$0.4} & 65.9{\fontsize{5.5}{6.5}\selectfont$\pm$0.3} & 67.1{\fontsize{5.5}{6.5}\selectfont$\pm$0.5} & \underline{64.9}{\fontsize{5.5}{6.5}\selectfont$\pm$1.7} & 72.7{\fontsize{5.5}{6.5}\selectfont$\pm$1.8} & \underline{75.9}{\fontsize{5.5}{6.5}\selectfont$\pm$2.3} & 76.2{\fontsize{5.5}{6.5}\selectfont$\pm$0.5} & \underline{80.1}{\fontsize{5.5}{6.5}\selectfont$\pm$0.4} & 81.7{\fontsize{5.5}{6.5}\selectfont$\pm$0.4} & \underline{55.8}{\fontsize{5.5}{6.5}\selectfont$\pm$0.2} & \underline{61.9}{\fontsize{5.5}{6.5}\selectfont$\pm$0.5} & \underline{65.0}{\fontsize{5.5}{6.5}\selectfont$\pm$0.4} \\
  & \textbf{HARVEST} & \textbf{52.1}{\fontsize{5.5}{6.5}\selectfont$\pm$0.2} & \textbf{57.5}{\fontsize{5.5}{6.5}\selectfont$\pm$0.5} & \textbf{59.8}{\fontsize{5.5}{6.5}\selectfont$\pm$0.7} & \textbf{67.8}{\fontsize{5.5}{6.5}\selectfont$\pm$0.4} & \textbf{71.9}{\fontsize{5.5}{6.5}\selectfont$\pm$0.5} & \textbf{73.3}{\fontsize{5.5}{6.5}\selectfont$\pm$0.5} & \textbf{67.1}{\fontsize{5.5}{6.5}\selectfont$\pm$0.9} & \textbf{74.0}{\fontsize{5.5}{6.5}\selectfont$\pm$0.4} & \textbf{76.6}{\fontsize{5.5}{6.5}\selectfont$\pm$0.5} & \textbf{76.8}{\fontsize{5.5}{6.5}\selectfont$\pm$0.2} & \textbf{80.7}{\fontsize{5.5}{6.5}\selectfont$\pm$0.3} & \underline{82.1}{\fontsize{5.5}{6.5}\selectfont$\pm$0.3} & \textbf{57.3}{\fontsize{5.5}{6.5}\selectfont$\pm$0.7} & \textbf{63.4}{\fontsize{5.5}{6.5}\selectfont$\pm$0.4} & \textbf{66.6}{\fontsize{5.5}{6.5}\selectfont$\pm$0.2} \\
\bottomrule
\end{tabular*}
\end{table*}

\begin{figure*}[!t]
\centering
\includegraphics[width=\textwidth]{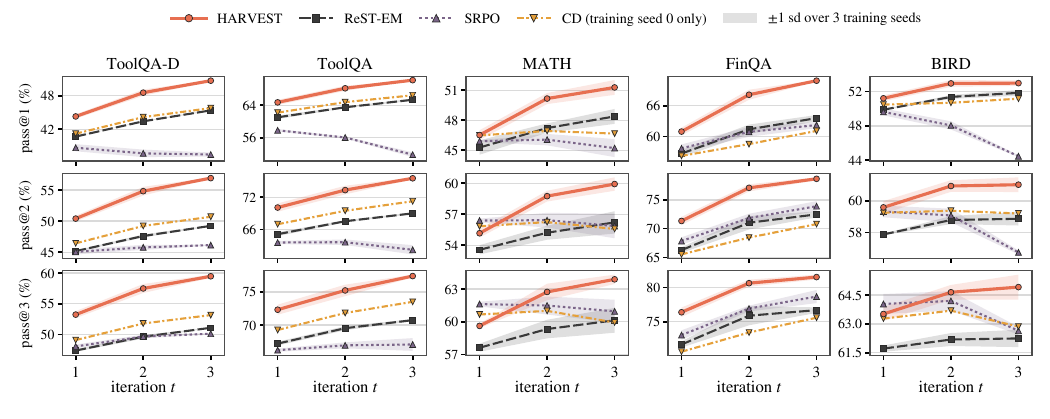}
\caption{Results over the iterations: test pass@1, pass@2, and pass@3 (\%) averaged over the three models, mean$\,\pm\,$standard deviation (band) over three training seeds. CD uses training seed 0 only.}
\label{fig:iters-methods}
\end{figure*}

\paragraph{Models.} We use Qwen3-8B \citep{yang2025qwen3}, Llama-3.1-8B-Instruct \citep{grattafiori2024llama3}, and Qwen3-4B-Instruct-2507 as {the models of the agent}.

\paragraph{{Benchmarks.}} We use \mbox{ToolQA-D} \citep{chen2025toolevo} and ToolQA \citep{zhuang2023toolqa} for tool use, MATH \citep{hendrycks2021math} for mathematics, FinQA \citep{chen2021finqa} for questions about financial reports, and BIRD \citep{li2023bird} for text-to-SQL. 

\paragraph{Agent.} The agent follows the ReAct loop of Section~\ref{sec:problem}. Its actions are tool calls on \mbox{ToolQA-D} and ToolQA, Python code on MATH, shell commands such as bash on FinQA, and read-only SQL queries on BIRD, where the agent ends by submitting a final query. A trajectory has at most 12 steps of up to 512 generated tokens each, and at most 16{,}384 tokens.

\paragraph{Training.}  We fine-tune LoRA adapters \citep{hu2022lora} for three epochs per iteration with the same {optimizer hyperparameters}, and each iteration continues from the previous weights. HARVEST samples up to {$k_1=3$ trajectories per question in the attempt of iteration 1 and $k_t=1$ per residual question in later iterations}. It makes one guided attempt per residual question with {$m=3$ transitions in the guidance of each step} and TF--IDF \citep{salton1988termweighting} as the similarity model. Appendix~\ref{app:protocol} gives the other training parameters.

 \begin{figure*}[t]
\centering
\includegraphics[width=\textwidth]{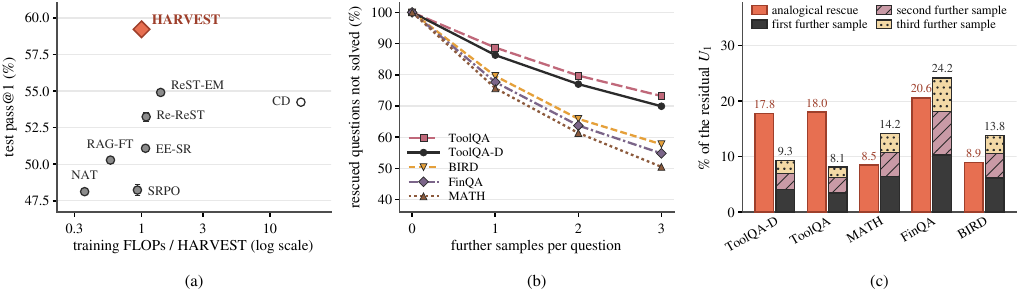}
\caption{{Training efficiency: (a) averaged pass@1 against training FLOPs over the 15 settings; (b) share of the iteration-1 rescued questions that further samples of the untrained agent do not solve, averaged over the three models; (c) share of the residual set that analogical rescue and further samples solve, {pooled} over the three models.}}
\label{fig:flops}
\end{figure*}

\begin{figure*}[t]
\centering
\includegraphics[width=\textwidth]{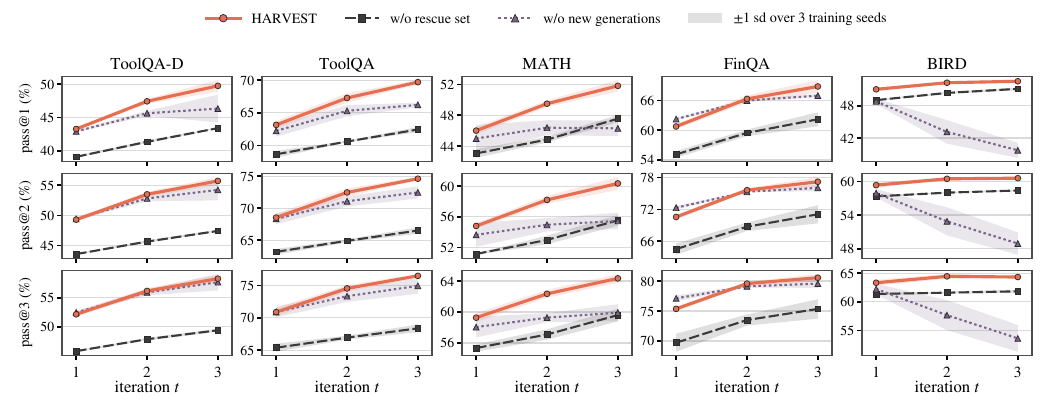}
\caption{{Ablation: Average pass@1, pass@2, and pass@3 (\%) over the iterations, averaged over the 15 settings.}}
\label{fig:ablations-sets}
\end{figure*}

\begin{figure*}[t]
\centering
\includegraphics[width=\textwidth]{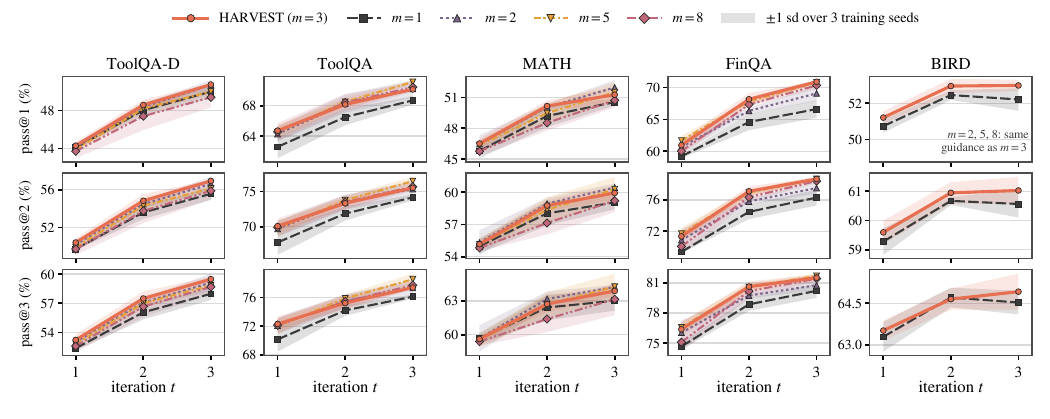}
\caption{{Number $m$ of transitions in the guidance: averaged pass@1, pass@2, and pass@3 (\%) over the iterations over the 15 settings. }}
\label{fig:ablations-m}
\end{figure*}

\begin{figure*}[t]
\centering
\includegraphics[width=\textwidth]{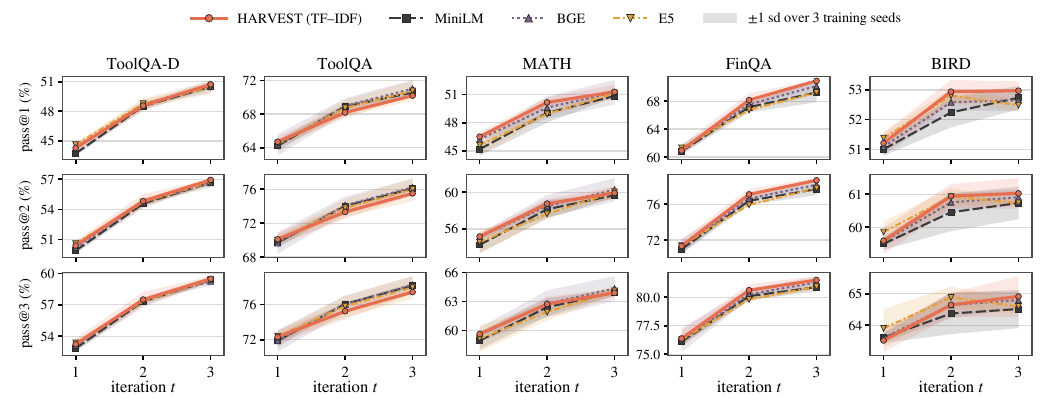}
\caption{{Similarity model: average pass@1, pass@2, and pass@3 (\%) over the iterations, averaged over the 15 settings.}}
\label{fig:ablations-sim}
\end{figure*}

\paragraph{Baselines.} We compare with seven self-training methods. ReST-EM \citep{singh2024restem} trains on its verified trajectories and repeats its collection and training for three iterations, as HARVEST does. EE-SR \citep{zhang2026earlyexperience} augments ReST-EM demonstrations with reflections on the agent's own alternative actions. CD (Counterfactual Distillation; \citealp{ge2026internalizing}) has the agent reflect, return to an earlier step and redo it, and trains on the revised actions without the reflection. SRPO \citep{liu2026srpo} retries each failed trajectory with a reflection written by the agent and trains on the verified retries with the reflection removed. RAG-FT (fine-tuning with retrieval-augmented generation; \citealp{ibrahim2025ftrag}) adds hints, written from failed trajectories and retrieved for each question, to the prompt and trains on the verified trajectories with the hints removed. NAT \citep{wang2024nat} trains on both verified and failed trajectories, each marked as correct or incorrect in its prompt. Re-ReST \citep{dou2024rerest} trains a reflector that repairs failed trajectories and adds the verified repairs to the agent's own verified trajectories. HARVEST, ReST-EM, CD, and SRPO repeat their collection and training for 3 iterations. EE-SR, RAG-FT, NAT, and Re-ReST have no iteration loop. Null is the untrained agent.

\paragraph{Evaluation.} We sample three trajectories per test question at temperature 0.7 and top-$p$ 1.0 and report pass@1-3. A FinQA answer is correct within 1\% relative error, and BIRD uses execution accuracy, where the final query must return the same result as the reference query. \mbox{ToolQA-D} results average its three API versions. 

\paragraph{Compute.} {We measure the end-to-end training compute of each method in FLOPs, which covers the collection of its trajectories and its training.}

\section{Experiments}
\label{sec:experiments}

We evaluate HARVEST in three parts. Section~\ref{sec:rq1} compares pass@1 to pass@3 with the baselines. Section~\ref{sec:rq2} compares the training efficiency. Section~\ref{sec:ablations} ablates the effects of components in HARVEST.

\subsection{Main Results}
\label{sec:rq1}

{Table~\ref{tab:main} compares} HARVEST with the baselines for Qwen3-8B, Llama-3.1-8B, and Qwen3-4B. {On average over the five benchmarks, HARVEST has the highest} pass@1, pass@2, and pass@3 with all three models. Compared with the best baseline, it raises average pass@1, pass@2, and pass@3 by 3.5, 5.1, and 5.1 points with Qwen3-8B, by 6.0, 5.6, and 4.9 points with Llama-3.1-8B, and by 3.1, 2.8, and 2.6 points with Qwen3-4B, respectively. Over the 15 settings (five benchmarks with three models), HARVEST has the highest pass@1 in 13, the highest pass@2 in 14, and the highest pass@3 in 12. Compared with the strongest baseline for each setting, on average over the models, HARVEST raises pass@1, pass@2, and pass@3 by 4.9, 6.2, and 6.3 points on \mbox{ToolQA-D}, by 3.7, 4.3, and 3.9 points on ToolQA, by 2.3, 2.4, and 1.9 points on MATH, by 4.9, 3.8, and 2.5 points on FinQA, and by 0.4, 0.7, and 0.9 points on BIRD, respectively.

Figure~\ref{fig:iters-methods} compares HARVEST with the baselines that have an iteration loop, ReST-EM, CD, and SRPO, over the three iterations. HARVEST has the highest average pass@1-3 in all three iterations. Compared with the best of these baselines, it raises average pass@1, pass@2, and pass@3 by 2.2, 2.5, and 2.4 points in iteration 1, by 4.2, 4.4, and 3.8 points in iteration 2, and by 4.3, 4.9, and 4.4 points in iteration 3, respectively. Over the 15 combinations of benchmark and iteration, on average over all models, HARVEST has the highest pass@1 in 15, the highest pass@2 in 14, and the highest pass@3 in 13. {Figure~\ref{fig:iters-methods-models} in Appendix~\ref{app:models} gives the results for each model.} These results show that HARVEST is effective. {We provide more case studies in  Appendix~\ref{app:cases}.}

\subsection{Training Efficiency}
\label{sec:rq2}

Figure~\ref{fig:flops}a compares the {end-to-end} training compute of HARVEST with the baselines, against the mean pass@1 over the 15 settings. {It covers all iterations of each method:} three for HARVEST, ReST-EM, CD, and SRPO, and one for EE-SR, RAG-FT, NAT, and Re-ReST. HARVEST has the highest mean pass@1, 59.2\%. The two baselines closest to it, ReST-EM (54.9\%) and CD (54.2\%), use 1.41 and 17.4 times the training FLOPs of HARVEST, respectively. Re-ReST, EE-SR, and SRPO use 1.09, 1.07, and 0.93 times its FLOPs, and the two baselines with the lowest compute, RAG-FT and NAT, use 0.57 and 0.36 times its FLOPs and reach 50.3\% and 48.1\%, respectively. Summed over the 15 settings, the strongest baseline for each setting uses 8.45 times the training FLOPs of HARVEST, so HARVEST saves 88\% of the training compute of these baselines. These results show that HARVEST is efficient while accurate in training compute.

We then show that analogical rescue cannot be replaced by sampling more. Figure~\ref{fig:flops}b,c compares analogical rescue with one to three further samples of the untrained agent per question. Figure~\ref{fig:flops}c shows that, with the same budget of {one trajectory per residual question}, one further sample solves fewer residual questions than one guided attempt of analogical rescue on every benchmark: 5.6\% against 13.8\% pooled over all settings. Even with two and three further samples, resampling still only solves 9.8\% and 12.9\%. Figure~\ref{fig:flops}b shows that the further samples miss most of the rescued questions: on average over the settings, one further sample misses 81.6\% of them, and three further samples still miss 61.2\%. {Figures~\ref{fig:flops-q8}--\ref{fig:flops-q4} in Appendix~\ref{app:models} give the results for each model.} These results show that, with an equal budget, analogical rescue solves more questions and solves questions that further sampling does not solve.

\subsection{Robustness and Ablations}
\label{sec:ablations}

Figure~\ref{fig:ablations-sets} ablates the effect of rescue set and new generations from HARVEST. Without the rescue set, the agent trains only on verified trajectories of its attempts. On average over the 15 settings, this lowers pass@1, pass@2, and pass@3 by 3.8, 4.5, and 4.6 points in iteration 1, by 5.2, 5.9, and 6.0 points in iteration 2, and by 5.1, 5.8, and 5.8 points in iteration 3, respectively. Without the new generations, the agent trains only on the rescue set. This lowers pass@1, pass@2, and pass@3 by 0.7, 0.3, and 0.1 points in iteration 1, by 3.3, 2.7, and 2.4 points in iteration 2, and by 5.4, 4.3, and 3.7 points in iteration 3, respectively. In iteration 3, pass@1, pass@2, and pass@3 are lower in 13, 14, and 14 of the 15 settings without the rescue set, respectively, and all three are lower in all 15 settings without the new generations. These results show that both the rescue set and the new generations are essential to HARVEST.

{Figures~\ref{fig:ablations-m} and~\ref{fig:ablations-sim} compare} HARVEST with variants that change the guidance of analogical rescue: the number $m$ of transitions in the guidance and the similarity model. On average over the 15 settings, $m=1$ changes pass@1, pass@2, and pass@3 by $-1.1$, $-1.1$, and $-1.0$ points in iteration 1, by $-1.4$, $-1.3$, and $-0.9$ points in iteration 2, and by $-1.6$, $-1.3$, and $-1.1$ points in iteration 3, respectively. Setting $m=2$ changes pass@1, pass@2, and pass@3 by $-0.2$, $-0.2$, and $-0.1$ points in iteration 1, by $-0.4$, $-0.3$, and $-0.1$ points in iteration 2, and by $-0.2$, $-0.2$, and $-0.2$ points in iteration 3, respectively. Setting $m=5$ changes pass@1, pass@2, and pass@3 by 0.0, $-0.1$, and $-0.1$ points in iteration 1, by $-0.2$, $-0.1$, and 0.0 points in iteration 2, and by $+0.1$, $+0.1$, and $+0.2$ points in iteration 3, respectively. Setting $m=8$ changes pass@1, pass@2, and pass@3 by $-0.5$, $-0.5$, and $-0.5$ points in iteration 1, by $-0.7$, $-0.7$, and $-0.5$ points in iteration 2, and by $-0.4$, $-0.4$, and $-0.3$ points in iteration 3, respectively. On BIRD, $m\geq2$ gives the same guidance as $m=3$.  Replacing TF--IDF with MiniLM~\citep{wang2020minilm,reimers2019sbert} as the similarity model changes pass@1, pass@2, and pass@3 by $-0.5$, $-0.5$, and $-0.3$ points in iteration 1, by $-0.4$, $-0.3$, and $-0.1$ points in iteration 2, and by $-0.4$, $-0.2$, and $-0.1$ points in iteration 3, respectively. BGE~\citep{xiao2024cpack} changes pass@1, pass@2, and pass@3 by $-0.1$, $-0.2$, and $-0.1$ points in iteration 1, by $-0.1$, $-0.1$, and $+0.1$ points in iteration 2, and by $-0.1$, 0.0, and $+0.1$ points in iteration 3, respectively. E5~\citep{wang2022e5} changes pass@1, pass@2, and pass@3 by $-0.1$, 0.0, and 0.0 points in iteration 1, by $-0.4$, $-0.4$, and $-0.2$ points in iteration 2, and by $-0.4$, $-0.2$, and $-0.1$ points in iteration 3, respectively. {Figures~\ref{fig:ablations-q8}--\ref{fig:ablations-q4} in Appendix~\ref{app:models} give the results for each model.} These results show that HARVEST is robust to the similarity model and to the number of transitions in the guidance.

\section{Conclusion}
\label{sec:conclusion}

HARVEST is a self-training framework in which the verified trajectories of an agent guide it on the questions that it fails. In each iteration, analogical rescue guides the agent at every step with actions from similar situations in its verified trajectories on other questions, and the guided trajectories that pass verification join the training set without the guidance. Over five benchmarks and three models, HARVEST has the highest pass@1, pass@2, and pass@3 in 13, 14, and 12 of the 15 settings, respectively, and saves 88\% of the training compute of the strongest baselines. With an equal budget, analogical rescue solves more residual questions than further sampling, and both the rescue set and the new generations contribute to the trained agent. HARVEST is also robust to the similarity model and to the number of {transitions}. These results show that the verified experience of an agent can guide it on its failed questions, without locating or correcting the errors in its failed trajectories.

\FloatBarrier
\ifarxiv\else   %
\section*{AI Use Statement}
Generative AI tools were used to assist with manuscript 
polishing, code implementation, and figure preparation. 
All AI-assisted outputs were reviewed and verified by 
the authors, who take full responsibility for the 
content of this work.
\section*{Impact Statement}
This work trains language agents on public benchmarks with rule-based verifiers and involves no human subjects or
personal data. A self-improving agent can reinforce shortcuts it finds in its own outputs, and the verifier alone does
not rule them out.
\fi

\bibliography{refs}
\bibliographystyle{icml2027}

\newpage
\appendix
\onecolumn
\FloatBarrier
\section{Training and Evaluation Parameters}
\label{app:protocol}

Table~\ref{tab:protocol} lists the training and evaluation parameters of HARVEST.

\begin{table}[!htbp]
\centering
\caption{Training and evaluation parameters of HARVEST, shared by all five benchmarks and three models.}
\label{tab:protocol}
\footnotesize
\setlength{\tabcolsep}{4pt}
\begin{tabular}{@{}p{0.25\linewidth}p{0.70\linewidth}@{}}
\toprule
Parameter & Value \\
\midrule
LoRA rank & 16 \\
LoRA $\alpha$ & 32 \\
LoRA dropout & 0 \\
LoRA bias & none \\
LoRA modules & all attention and MLP projections \\
Precision & bfloat16 \\
Optimizer & AdamW, with its other parameters at the PyTorch defaults \\
Learning rate & $10^{-5}$, constant \\
Batch size & 8 trajectories \\
Gradient accumulation & 8 steps of 1 trajectory \\
Gradient clipping & norm 1.0 \\
Epochs & 3 per iteration, with one optimizer state \\
Loss & cross-entropy on the thought and action of every step \\
Maximum length & 16{,}384 tokens; longer trajectories are dropped, not truncated \\
\midrule
Temperature & 0.7, for attempts, guided attempts, and evaluation \\
Top-$p$ & 1.0 \\
Thinking & disabled for Qwen3-8B \\
Evaluated adapter & after epoch 3 of an iteration, once per training seed: the last iteration in Table~\ref{tab:main}, and each iteration in Figures~\ref{fig:iters-methods} and~\ref{fig:ablations-sets}--\ref{fig:ablations-sim} \\
\bottomrule
\end{tabular}
\end{table}

\FloatBarrier
\section{Analogical Rescue and Further Samples}
\label{app:resample}

Table~\ref{tab:resample} gives the {detailed} numbers of Figure~\ref{fig:flops}b,c (Section~\ref{sec:rq2}) for every setting.

\begin{table*}[!htbp]
\centering
\caption{Rescues against 1, 2, and 3 further samples of the untrained agent on its residual $U_1$. Missed: rescued questions that the samples do not solve (\%, mean$\,\pm\,$standard deviation over three training seeds).}
\label{tab:resample}
\footnotesize
\setlength{\tabcolsep}{4pt}
\begin{tabular}{@{}llrrrrrccc@{}}
\toprule
 & & & & \multicolumn{3}{c}{Solved by further samples} & \multicolumn{3}{c}{Rescues missed (\%)} \\
\cmidrule(lr){5-7}\cmidrule(l){8-10}
Benchmark & Model & $|U_1|$ & $|R_1|$ & 1 & 2 & 3 & 1 & 2 & 3 \\
\midrule
 \multirow{3}{*}{\mbox{ToolQA-D}} & Qwen3-8B & 5{,}368 & 1{,}118 & 195 & 337 & 448 & 88.3{\scriptsize$\,\pm\,$0.4} & 80.4{\scriptsize$\,\pm\,$0.4} & 74.5{\scriptsize$\,\pm\,$1.2} \\
  & Llama-3.1-8B & 6{,}290 & 1{,}125 & 346 & 594 & 792 & 83.9{\scriptsize$\,\pm\,$0.8} & 72.9{\scriptsize$\,\pm\,$1.8} & 64.3{\scriptsize$\,\pm\,$1.3} \\
  & Qwen3-4B & 5{,}789 & 867 & 168 & 287 & 381 & 86.7{\scriptsize$\,\pm\,$1.0} & 77.7{\scriptsize$\,\pm\,$1.1} & 70.9{\scriptsize$\,\pm\,$1.8} \\
\midrule
 \multirow{3}{*}{ToolQA} & Qwen3-8B & 2{,}475 & 581 & 85 & 160 & 212 & 90.0{\scriptsize$\,\pm\,$0.7} & 81.6{\scriptsize$\,\pm\,$2.7} & 75.1{\scriptsize$\,\pm\,$3.3} \\
  & Llama-3.1-8B & 2{,}824 & 547 & 126 & 225 & 295 & 87.0{\scriptsize$\,\pm\,$1.1} & 78.3{\scriptsize$\,\pm\,$2.0} & 72.0{\scriptsize$\,\pm\,$3.3} \\
  & Qwen3-4B & 2{,}640 & 303 & 60 & 105 & 139 & 89.2{\scriptsize$\,\pm\,$1.4} & 79.4{\scriptsize$\,\pm\,$1.9} & 72.5{\scriptsize$\,\pm\,$2.4} \\
\midrule
 \multirow{3}{*}{MATH} & Qwen3-8B & 5{,}183 & 668 & 372 & 629 & 830 & 81.1{\scriptsize$\,\pm\,$0.8} & 69.3{\scriptsize$\,\pm\,$2.1} & 59.5{\scriptsize$\,\pm\,$1.3} \\
  & Llama-3.1-8B & 6{,}941 & 282 & 446 & 763 & 1{,}017 & 72.6{\scriptsize$\,\pm\,$2.0} & 56.3{\scriptsize$\,\pm\,$2.6} & 44.5{\scriptsize$\,\pm\,$2.1} \\
  & Qwen3-4B & 4{,}296 & 441 & 228 & 378 & 485 & 73.4{\scriptsize$\,\pm\,$0.7} & 58.5{\scriptsize$\,\pm\,$1.2} & 47.4{\scriptsize$\,\pm\,$2.0} \\
\midrule
 \multirow{3}{*}{FinQA} & Qwen3-8B & 1{,}232 & 244 & 130 & 222 & 274 & 73.2{\scriptsize$\,\pm\,$4.2} & 56.9{\scriptsize$\,\pm\,$2.9} & 48.4{\scriptsize$\,\pm\,$6.0} \\
  & Llama-3.1-8B & 3{,}665 & 843 & 423 & 757 & 1{,}035 & 82.8{\scriptsize$\,\pm\,$1.8} & 69.1{\scriptsize$\,\pm\,$2.5} & 58.8{\scriptsize$\,\pm\,$2.8} \\
  & Qwen3-4B & 1{,}086 & 144 & 63 & 108 & 139 & 77.0{\scriptsize$\,\pm\,$4.5} & 65.2{\scriptsize$\,\pm\,$4.2} & 57.1{\scriptsize$\,\pm\,$4.1} \\
\midrule
 \multirow{3}{*}{BIRD} & Qwen3-8B & 3{,}793 & 375 & 172 & 302 & 407 & 82.5{\scriptsize$\,\pm\,$1.7} & 71.5{\scriptsize$\,\pm\,$1.3} & 64.1{\scriptsize$\,\pm\,$1.3} \\
  & Llama-3.1-8B & 3{,}782 & 363 & 354 & 605 & 772 & 71.1{\scriptsize$\,\pm\,$1.7} & 53.2{\scriptsize$\,\pm\,$1.9} & 43.3{\scriptsize$\,\pm\,$1.0} \\
  & Qwen3-4B & 3{,}563 & 255 & 160 & 275 & 356 & 85.2{\scriptsize$\,\pm\,$1.1} & 72.9{\scriptsize$\,\pm\,$2.1} & 65.7{\scriptsize$\,\pm\,$1.1} \\
\midrule
 \multicolumn{2}{@{}l}{All 15 settings} & 58{,}928 & 8{,}157 & 3{,}328 & 5{,}747 & 7{,}581 & 81.6 & 69.5 & 61.2 \\
\bottomrule
\end{tabular}
\end{table*}

\FloatBarrier
\section{Results for Each Model}
\label{app:models}
\label{app:details}

\begin{figure*}[p]
\centering
\includegraphics[width=\textwidth]{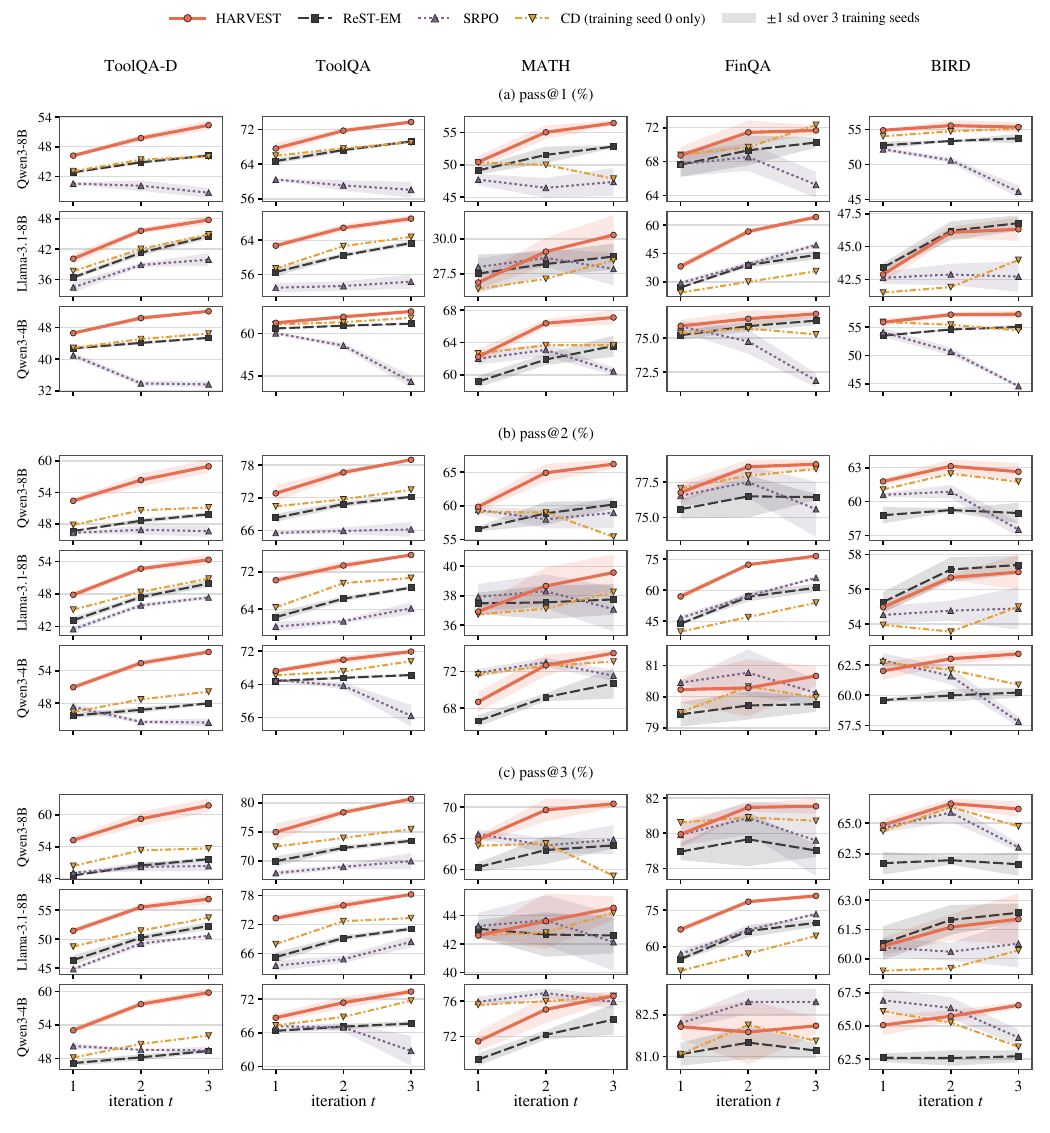}
\caption{{Results over the iterations for each model (rows): test (a) pass@1, (b) pass@2, and (c) pass@3 (\%), mean$\,\pm\,$standard deviation (band) over three training seeds. CD uses training seed 0 only.}}
\label{fig:iters-methods-models}
\end{figure*}

\begin{figure*}[p]
\centering
\includegraphics[width=0.9897\textwidth]{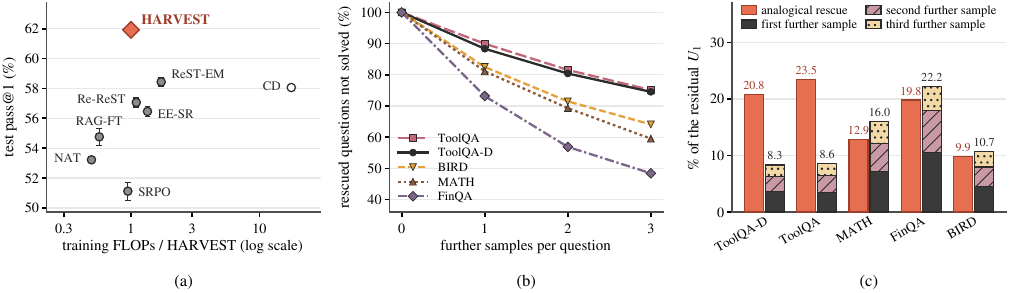}
\caption{Training efficiency with Qwen3-8B, reported as in Figure~\ref{fig:flops}: (a) over the five benchmarks, and (b) and (c) over the three training seeds of the model.}
\label{fig:flops-q8}
\vspace{10pt}
\includegraphics[width=0.9792\textwidth]{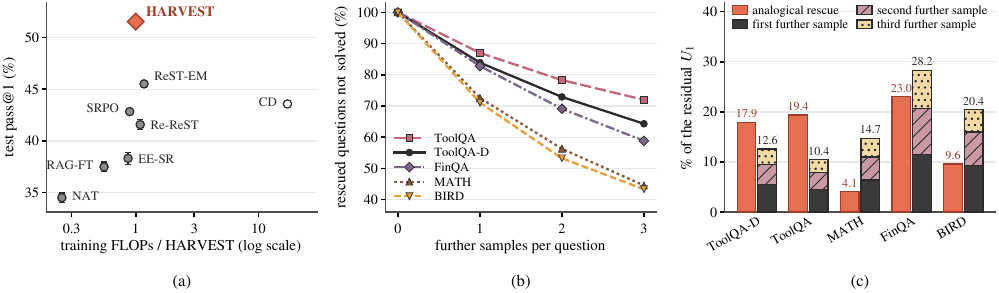}
\caption{Training efficiency with Llama-3.1-8B, reported as in Figure~\ref{fig:flops-q8}.}
\label{fig:flops-ll}
\vspace{10pt}
\includegraphics[width=\textwidth]{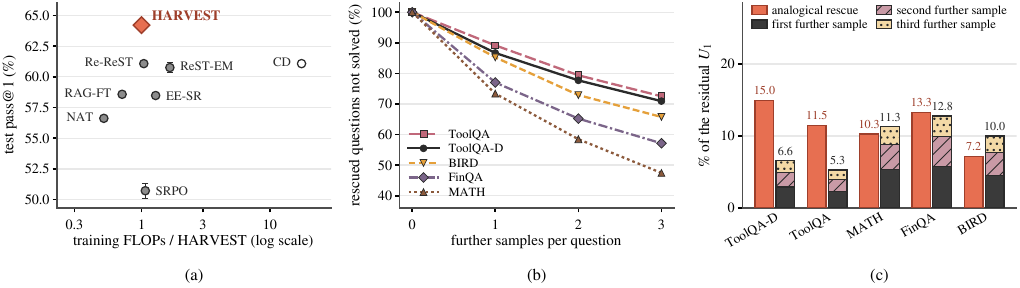}
\caption{Training efficiency with Qwen3-4B, reported as in Figure~\ref{fig:flops-q8}.}
\label{fig:flops-q4}
\end{figure*}

\begin{figure*}[p]
\centering
\includegraphics[width=\textwidth]{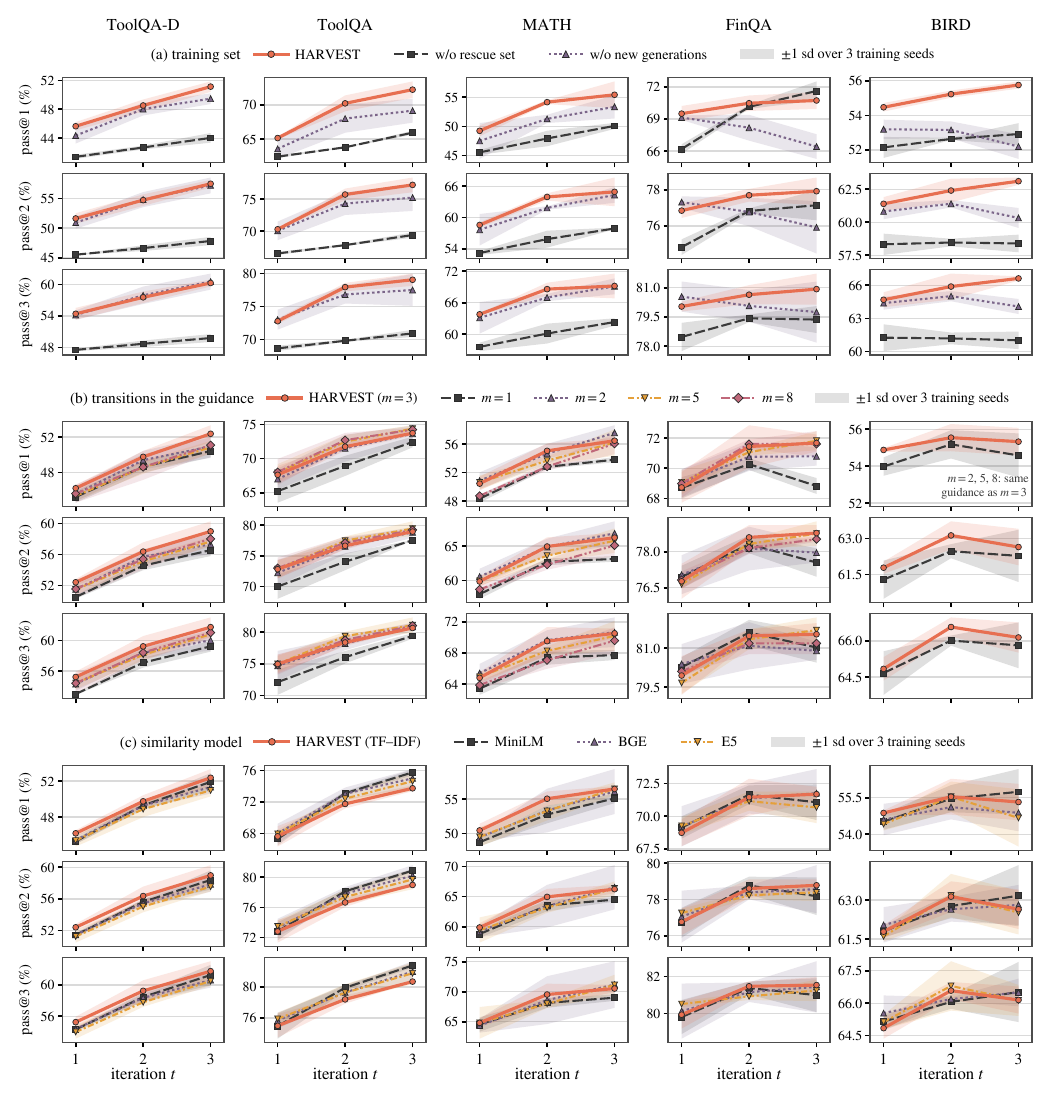}
\caption{Ablations with Qwen3-8B: test pass@1, pass@2, and pass@3 (\%) over the iterations, reported as in Figures~\ref{fig:ablations-sets}--\ref{fig:ablations-sim}. The bands show the standard deviation over three training seeds.}
\label{fig:ablations-q8}
\end{figure*}

\begin{figure*}[p]
\centering
\includegraphics[width=\textwidth]{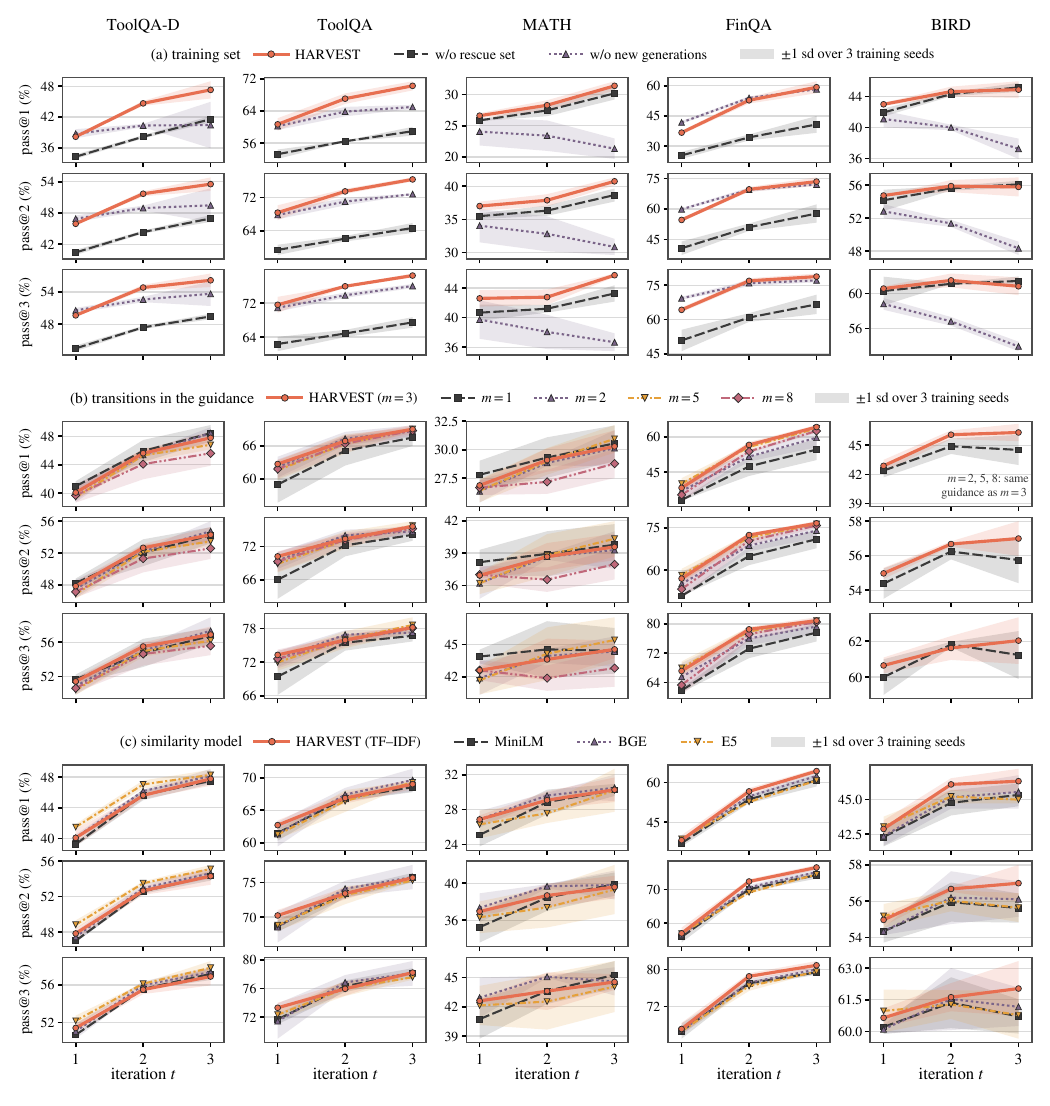}
\caption{Ablations with Llama-3.1-8B, reported as in Figure~\ref{fig:ablations-q8}.}
\label{fig:ablations-ll}
\end{figure*}

\begin{figure*}[p]
\centering
\includegraphics[width=\textwidth]{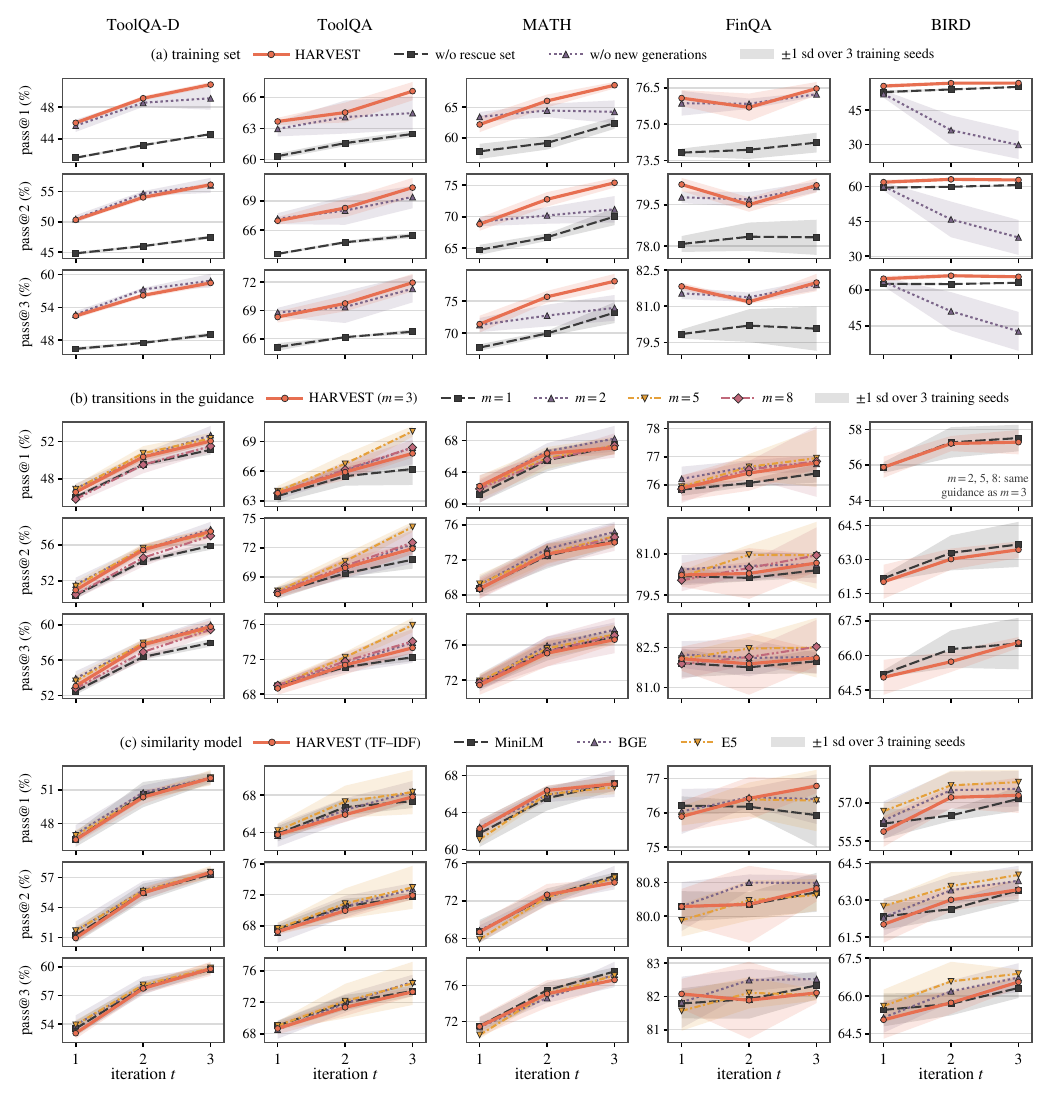}
\caption{Ablations with Qwen3-4B, reported as in Figure~\ref{fig:ablations-q8}.}
\label{fig:ablations-q4}
\end{figure*}

{Figure~\ref{fig:iters-methods-models} gives} Figure~\ref{fig:iters-methods} (Section~\ref{sec:rq1}) for each model. Figures~\ref{fig:flops-q8}--\ref{fig:flops-q4} give Figure~\ref{fig:flops} (Section~\ref{sec:rq2}) for each model. Figures~\ref{fig:ablations-q8}--\ref{fig:ablations-q4} give Figures~\ref{fig:ablations-sets}, \ref{fig:ablations-m}, and~\ref{fig:ablations-sim} (Section~\ref{sec:ablations}) for each model, as (a), (b), and (c).

\FloatBarrier
\section{Case Study}
\label{app:cases}

This section shows three cases with Qwen3-4B, the example of Figure~\ref{fig:case} and two further questions on ToolQA and BIRD, where long thoughts and observations are cut ([\ldots]). {Each guided step shows the guidance as the agent sees it.}

\begingroup
\definecolor{ccInk}{HTML}{3B2F2A}\definecolor{ccBad}{HTML}{B7412E}\definecolor{ccGuide}{HTML}{E5A03A}\definecolor{ccGood}{HTML}{5F8F30}%
\newcommand{\ccT}[1]{{\ttfamily #1}}%
\newcommand{\ccBadT}[1]{\textcolor{ccBad}{\bfseries #1}}%
\newcommand{\ccGoodT}[1]{\textcolor{ccGood!80!black}{\bfseries #1}}%
\newcommand{\ccGuideT}[1]{\textcolor{ccGuide!50!black}{\bfseries #1}}%
\newcommand{\ccLab}[1]{\textcolor{ccInk!70}{\itshape #1}\ }%
\newcommand{\ccG}[1]{{\rmfamily\color{ccInk!78}#1}}%
\newcommand{\ccStage}[4]{\par\addvspace{7pt}\noindent{\setlength{\fboxsep}{2.5pt}\colorbox{#1}{\textcolor{white}{\bfseries\strut\,#2\,}}}%
\ \ {\bfseries #3}\hfill #4\par\nopagebreak\vspace{1pt}}%
\newcommand{\ccLine}[1]{\par\noindent\hangindent=1em\hangafter=1 #1}%
\newtcolorbox{cccard}[1]{enhanced, breakable, colback=white, colframe=ccInk!45, boxrule=0.6pt, arc=2pt,
  left=7pt, right=7pt, top=3pt, bottom=6pt, before skip=10pt, after skip=10pt, colbacktitle=ccInk!7, coltitle=ccInk,
  fonttitle=\footnotesize\raggedright\frenchspacing, toptitle=4pt, bottomtitle=4pt, titlerule=0.4pt, title={#1},
  before upper={\footnotesize\color{ccInk}\raggedright\frenchspacing\setlength{\parindent}{0pt}}}%
\newtcolorbox{ccstep}[2]{enhanced, blanker, borderline west={1.4pt}{0pt}{#1}, left=41pt, top=1.5pt, bottom=1.5pt,
  before skip=4pt, after skip=4pt, before upper={\raggedright\setlength{\parindent}{0pt}},
  overlay={\node[anchor=north west, inner sep=0pt, font=\footnotesize\bfseries, text=ccInk] at ([xshift=8pt,yshift=-2.6pt]frame.north west) {Step #2};}}%
\newtcolorbox{ccret}{enhanced, frame hidden, boxrule=0pt, colback=ccGuide!15, arc=1.2pt, left=4pt, right=4pt, top=2pt,
  bottom=2pt, before skip=2pt, after skip=2.5pt, before upper={\raggedright\setlength{\parindent}{0pt}%
  \textcolor{ccGuide!50!black}{\bfseries Guidance shown to the agent at this step}}}%
\begin{cccard}{\textbf{Case 1} (ToolQA, the example of Figure~\ref{fig:case}).\ \ What state is Union Teller Coffee Counter located in?\par\vspace{1.5pt}\textbf{Reference answer:} \ccT{TN}}
\ccStage{ccBad}{Before}{a sample of $\pi_0$ without guidance}{answer \ccT{Unknown},\ \ccBadT{wrong\ $\times$}}
\begin{ccstep}{ccBad!70}{1}
\ccLine{\ccLab{Thought:}To find the state in which \textquotedbl{}Union Teller Coffee Counter\textquotedbl{} is located, I need to access a database that contains business locations. [\ldots] First, I will load the coffee database.}
\ccLine{\ccLab{Action:}\ccT{LoadDB \{\textquotedbl{}DBName\textquotedbl{}:\allowbreak{} \textquotedbl{}\ccBadT{coffee}\textquotedbl{}\}}}
\ccLine{{\color{ccInk!62}\ccLab{Observation:}We have successfully loaded the coffee database, including the following columns: Date, Open, High, Low, Close, Volume, Currency.}}
\end{ccstep}
\begin{ccstep}{ccBad!70}{2}
\ccLine{\ccLab{Thought:}The coffee database does not contain the necessary information about the location or state of \textquotedbl{}Union Teller Coffee Counter.\textquotedbl{} It only includes financial data like Date, Open, High, Low [\ldots] This suggests that the coffee database might not be suitable for answering the question about the location of the coffee shop.}
\ccLine{\ccLab{Action:}\ccT{Finish \{\textquotedbl{}answer\textquotedbl{}:\allowbreak{} \textquotedbl{}\ccBadT{Unknown}\textquotedbl{}\}}}
\end{ccstep}
\ccStage{ccGuide!85!black}{Guided attempt}{$\pi_0$ with the retrieved transitions at every step}{answer \ccT{TN},\ \ccGoodT{verified\ $\checkmark$}}
\begin{ccstep}{ccGuide}{1}
\begin{ccret}
\ccLine{\ccG{[STEP GUIDANCE retrieved from verified-correct solutions of OTHER questions that were in a similar situation. These are procedure hints, NOT the answer to this question --- adapt the column names and values to the question you are actually solving.]}}
\ccLine{\ccG{- [yelp/easy, step 1 of a solution to \textquotedbl{}What state is POLISHED located in?\textquotedbl{}]} \ccT{LoadDB \{\textquotedbl{}DBName\textquotedbl{}:\allowbreak{} \textquotedbl{}\ccGuideT{yelp}\textquotedbl{}\}} \ccG{(reason: To find the state in which the business \textquotedbl{}POLISHED\textquotedbl{} is located, I need to access a database that contains business names and their associated states. [\ldots] First, I will load the Yelp database.)}}
\ccLine{\ccG{- [yelp/easy, step 1 of a solution to \textquotedbl{}What state is Larlyn Property Management located in?\textquotedbl{}]} \ccT{LoadDB \{\textquotedbl{}DBName\textquotedbl{}:\allowbreak{} \textquotedbl{}airbnb\textquotedbl{}\}} \ccG{(reason: To find the state in which \textquotedbl{}Larlyn Property Management\textquotedbl{} is located, I need to access a database that contains business information such as names and locations. [\ldots] First, I will load the Airbnb database.)}}
\ccLine{\ccG{[end of step guidance]}}
\end{ccret}
\ccLine{\ccLab{Thought:}To find the state in which \textquotedbl{}Union Teller Coffee Counter\textquotedbl{} is located, I need to access a database that contains business names and their associated states. [\ldots] First, I will load the Yelp database.}
\ccLine{\ccLab{Action:}\ccT{LoadDB \{\textquotedbl{}DBName\textquotedbl{}:\allowbreak{} \textquotedbl{}\ccGoodT{yelp}\textquotedbl{}\}}}
\ccLine{{\color{ccInk!62}\ccLab{Observation:}We have successfully loaded the yelp database, including the following columns: business\_id, name, address, city, state, postal\_code, latitude, longitude, stars [\ldots]}}
\end{ccstep}
\begin{ccstep}{ccGuide}{2}
\begin{ccret}
\ccLine{\ccG{[STEP GUIDANCE retrieved from verified-correct solutions of OTHER questions [\ldots]]}}
\ccLine{\ccG{- [yelp/easy, step 2 of a solution to \textquotedbl{}What state is POLISHED located in?\textquotedbl{}]} \ccT{FilterDB \{\textquotedbl{}condition\textquotedbl{}:\allowbreak{} \textquotedbl{}name=\allowbreak{}\ccGuideT{POLISHED}\textquotedbl{}\}} \ccG{(reason: Now that the Yelp database is loaded, I will filter the data to find the business named \textquotedbl{}POLISHED\textquotedbl{} and retrieve its state.)}}
\ccLine{\ccG{[end of step guidance]}}
\end{ccret}
\ccLine{\ccLab{Thought:}Now that the Yelp database is loaded, I will filter the data to find the business named \textquotedbl{}Union Teller Coffee Counter\textquotedbl{} and retrieve its state.}
\ccLine{\ccLab{Action:}\ccT{FilterDB \{\textquotedbl{}condition\textquotedbl{}:\allowbreak{} \textquotedbl{}name=\allowbreak{}\ccGoodT{Union Teller Coffee Counter}\textquotedbl{}\}}}
\ccLine{{\color{ccInk!62}\ccLab{Observation:}We have successfully filtered the data (1 rows).}}
\end{ccstep}
\begin{ccstep}{ccGuide}{3}
\begin{ccret}
\ccLine{\ccG{[STEP GUIDANCE retrieved from verified-correct solutions of OTHER questions [\ldots]]}}
\ccLine{\ccG{- [yelp/easy, step 3 of a solution to \textquotedbl{}What state is POLISHED located in?\textquotedbl{}]} \ccT{GetValue \{\textquotedbl{}column\_\allowbreak{}name\textquotedbl{}:\allowbreak{} \textquotedbl{}\ccGuideT{state}\textquotedbl{}\}} \ccG{(reason: The filtering action has successfully retrieved the data for \textquotedbl{}POLISHED\textquotedbl{}. Now, I need to extract the state from this row.)}}
\ccLine{\ccG{[end of step guidance]}}
\end{ccret}
\ccLine{\ccLab{Thought:}The filtering action has successfully retrieved the data for \textquotedbl{}Union Teller Coffee Counter\textquotedbl{}. Now, I need to extract the state from this row.}
\ccLine{\ccLab{Action:}\ccT{GetValue \{\textquotedbl{}column\_\allowbreak{}name\textquotedbl{}:\allowbreak{} \textquotedbl{}\ccGoodT{state}\textquotedbl{}\}}}
\ccLine{{\color{ccInk!62}\ccLab{Observation:}\{\textquotedbl{}state\textquotedbl{}: \textquotedbl{}TN\textquotedbl{}\}}}
\end{ccstep}
\begin{ccstep}{ccGuide}{4}
\begin{ccret}
\ccLine{\ccG{[STEP GUIDANCE retrieved from verified-correct solutions of OTHER questions [\ldots]]}}
\ccLine{\ccG{- [yelp/easy, step 4 of a solution to \textquotedbl{}What state is The Tennessean located in?\textquotedbl{}]} \ccT{Finish \{\textquotedbl{}answer\textquotedbl{}:\allowbreak{} \textquotedbl{}\textless{}final answer\textgreater{}\textquotedbl{}\}} \ccG{(reason: The state in which \textquotedbl{}The Tennessean\textquotedbl{} is located is TN (Tennessee).)}}
\ccLine{\ccG{[end of step guidance]}}
\end{ccret}
\ccLine{\ccLab{Thought:}The state in which \textquotedbl{}Union Teller Coffee Counter\textquotedbl{} is located is TN.}
\ccLine{\ccLab{Action:}\ccT{Finish \{\textquotedbl{}answer\textquotedbl{}:\allowbreak{} \textquotedbl{}\ccGoodT{TN}\textquotedbl{}\}}}
\end{ccstep}
\ccStage{ccGood!90!black}{After training}{attempt of $\pi_1$ in iteration 2, without guidance}{answer \ccT{TN},\ \ccGoodT{verified\ $\checkmark$}}
\begin{ccstep}{ccGood!80}{1}
\ccLine{\ccLab{Thought:}To find the state in which \textquotedbl{}Union Teller Coffee Counter\textquotedbl{} is located, I need to access a database that contains business locations. [\ldots] First, I will load the Yelp database.}
\ccLine{\ccLab{Action:}\ccT{LoadDB \{\textquotedbl{}DBName\textquotedbl{}:\allowbreak{} \textquotedbl{}\ccGoodT{yelp}\textquotedbl{}\}}}
\ccLine{{\color{ccInk!62}\ccLab{Observation:}We have successfully loaded the yelp database, including the following columns: business\_id, name, address, city, state, postal\_code, latitude, longitude, stars [\ldots]}}
\end{ccstep}
\begin{ccstep}{ccGood!80}{2}
\ccLine{\ccLab{Thought:}Now that the Yelp database is loaded, I will filter the data to find the business named \textquotedbl{}Union Teller Coffee Counter\textquotedbl{} and retrieve its state.}
\ccLine{\ccLab{Action:}\ccT{FilterDB \{\textquotedbl{}condition\textquotedbl{}:\allowbreak{} \textquotedbl{}name=\allowbreak{}\ccGoodT{Union Teller Coffee Counter}\textquotedbl{}\}}}
\ccLine{{\color{ccInk!62}\ccLab{Observation:}We have successfully filtered the data (1 rows).}}
\end{ccstep}
\begin{ccstep}{ccGood!80}{3}
\ccLine{\ccLab{Thought:}The filtering successfully retrieved the data for \textquotedbl{}Union Teller Coffee Counter.\textquotedbl{} Now, I need to extract the state from this row.}
\ccLine{\ccLab{Action:}\ccT{GetValue \{\textquotedbl{}column\_\allowbreak{}name\textquotedbl{}:\allowbreak{} \textquotedbl{}\ccGoodT{state}\textquotedbl{}\}}}
\ccLine{{\color{ccInk!62}\ccLab{Observation:}\{\textquotedbl{}state\textquotedbl{}: \textquotedbl{}TN\textquotedbl{}\}}}
\end{ccstep}
\begin{ccstep}{ccGood!80}{4}
\ccLine{\ccLab{Thought:}The state in which Union Teller Coffee Counter is located is Tennessee (TN).}
\ccLine{\ccLab{Action:}\ccT{Finish \{\textquotedbl{}answer\textquotedbl{}:\allowbreak{} \textquotedbl{}\ccGoodT{TN}\textquotedbl{}\}}}
\end{ccstep}
\end{cccard}

\begin{cccard}{\textbf{Case 2} (ToolQA).\ \ What is the total number of flights operated by Endeavor Air Inc. on 2022-04-09?\par\vspace{1.5pt}\textbf{Reference answer:} \ccT{495}}
\ccStage{ccBad}{Before}{a sample of $\pi_0$ without guidance}{answer \ccT{0},\ \ccBadT{wrong\ $\times$}}
\begin{ccstep}{ccBad!70}{1}
\ccLine{\ccLab{Thought:}To find the total number of flights operated by Endeavor Air Inc. on 2022-04-09, I first need to load the flights database to access its structure and data.}
\ccLine{\ccLab{Action:}\ccT{LoadDB \{\textquotedbl{}DBName\textquotedbl{}:\allowbreak{} \textquotedbl{}flights\textquotedbl{}\}}}
\ccLine{{\color{ccInk!62}\ccLab{Observation:}We have successfully loaded the flights database, including the following columns: FlightDate, Airline, Origin, Dest, Cancelled, Diverted, CRSDepTime, DepTime [\ldots]}}
\end{ccstep}
\begin{ccstep}{ccBad!70}{2}
\ccLine{\ccLab{Thought:}The database contains a column \textquotedbl{}Operating\_Airline\textquotedbl{} which likely represents the airline operating the flight. I need to filter the data to find all flights operated by \textquotedbl{}Endeavor Air Inc.\textquotedbl{} on \textquotedbl{}2022-04-09\textquotedbl{}.}
\ccLine{\ccLab{Action:}\ccT{FilterDB \{\textquotedbl{}condition\textquotedbl{}:\allowbreak{} \textquotedbl{}\ccBadT{Operating\_\allowbreak{}Airline=\allowbreak{}Endeavor Air Inc.\allowbreak{}},\allowbreak{} FlightDate=\allowbreak{}2022-04-09\textquotedbl{}\}}}
\ccLine{{\color{ccInk!62}\ccLab{Observation:}Filtering 'Operating\_Airline=Endeavor Air Inc.' returned 0 rows --- value not found in column 'Operating\_Airline'. Example values in 'Operating\_Airline': ['C5', 'G7' [\ldots]}}
\end{ccstep}
\begin{ccstep}{ccBad!70}{3}
\ccLine{\ccLab{Thought:}The filtering returned no results, likely because \textquotedbl{}Endeavor Air Inc.\textquotedbl{} is not present in the \textquotedbl{}Operating\_Airline\textquotedbl{} column. [\ldots] Therefore, the total number of flights operated by Endeavor Air Inc. on that date is zero.}
\ccLine{\ccLab{Action:}\ccT{Finish \{\textquotedbl{}answer\textquotedbl{}:\allowbreak{} \textquotedbl{}\ccBadT{0}\textquotedbl{}\}}}
\end{ccstep}
\ccStage{ccGuide!85!black}{Guided attempt}{$\pi_0$ with the retrieved transitions at every step}{answer \ccT{495},\ \ccGoodT{verified\ $\checkmark$}}
\begin{ccstep}{ccGuide}{1}
\begin{ccret}
\ccLine{\ccG{[STEP GUIDANCE retrieved from verified-correct solutions of OTHER questions that were in a similar situation. These are procedure hints, NOT the answer to this question --- adapt the column names and values to the question you are actually solving.]}}
\ccLine{\ccG{- [flights/hard, step 1 of a solution to \textquotedbl{}What is the total number of flights operated by Delta Air Lines Inc. on 2022-04-27?\textquotedbl{}]} \ccT{LoadDB \{\textquotedbl{}DBName\textquotedbl{}:\allowbreak{} \textquotedbl{}flights\textquotedbl{}\}} \ccG{(reason: To determine the total number of flights operated by Delta Air Lines Inc. on 2022-04-27, I first need to load the flights database to access the relevant data.)}}
\ccLine{\ccG{[end of step guidance]}}
\end{ccret}
\ccLine{\ccLab{Thought:}To find the total number of flights operated by Endeavor Air Inc. on 2022-04-09, I first need to load the flights database to access the relevant data.}
\ccLine{\ccLab{Action:}\ccT{LoadDB \{\textquotedbl{}DBName\textquotedbl{}:\allowbreak{} \textquotedbl{}flights\textquotedbl{}\}}}
\ccLine{{\color{ccInk!62}\ccLab{Observation:}We have successfully loaded the flights database, including the following columns: FlightDate, Airline, Origin, Dest, Cancelled, Diverted, CRSDepTime, DepTime [\ldots]}}
\end{ccstep}
\begin{ccstep}{ccGuide}{2}
\begin{ccret}
\ccLine{\ccG{[STEP GUIDANCE retrieved from verified-correct solutions of OTHER questions [\ldots]]}}
\ccLine{\ccG{- [flights/hard, step 2 of a solution to \textquotedbl{}What is the total number of flights operated by Delta Air Lines Inc. on 2022-04-27?\textquotedbl{}]} \ccT{FilterDB \{\textquotedbl{}condition\textquotedbl{}:\allowbreak{} \textquotedbl{}Airline=\allowbreak{}Delta,\allowbreak{} FlightDate=\allowbreak{}2022-04-27\textquotedbl{}\}} \ccG{(reason: The database now has the necessary columns, including \textquotedbl{}Airline\textquotedbl{} and \textquotedbl{}FlightDate\textquotedbl{}. I need to filter the flights to only include those operated by Delta Air Lines Inc. on 2022-04-27.)}}
\ccLine{\ccG{- [flights/hard, step 2 of a solution to \textquotedbl{}What is the total number of flights operated by Frontier Airlines Inc. on 2022-05-27?\textquotedbl{}]} \ccT{FilterDB \{\textquotedbl{}condition\textquotedbl{}:\allowbreak{} \textquotedbl{}Operating\_\allowbreak{}Airline=\allowbreak{}Frontier Airlines Inc.\allowbreak{},\allowbreak{} FlightDate=\allowbreak{}2022-05-27\textquotedbl{}\}} \ccG{(reason: The database now contains the necessary columns, including \textquotedbl{}Airline\textquotedbl{} and \textquotedbl{}FlightDate\textquotedbl{}. [\ldots] I will first check the \textquotedbl{}Operating\_Airline\textquotedbl{} column to identify if \textquotedbl{}Frontier Airlines Inc.\textquotedbl{} is listed there.)}}
\ccLine{\ccG{- [flights/hard, step 2 of a solution to \textquotedbl{}What is the total number of flights operated by JetBlue Airways on 2022-01-04?\textquotedbl{}]} \ccT{FilterDB \{\textquotedbl{}condition\textquotedbl{}:\allowbreak{} \textquotedbl{}IATA\_\allowbreak{}Code\_\allowbreak{}Marketing\_\allowbreak{}Airline=\allowbreak{}JB,\allowbreak{} FlightDate=\allowbreak{}2022-01-04\textquotedbl{}\}} \ccG{(reason: The database has been successfully loaded, and I now need to filter the flights for those operated by JetBlue Airways on 2022-01-04. [\ldots] I will filter the data accordingly.)}}
\ccLine{\ccG{[end of step guidance]}}
\end{ccret}
\ccLine{\ccLab{Thought:}The database has been loaded, and I now need to filter the flights to identify those operated by Endeavor Air Inc. on 2022-04-09. [\ldots] I will filter the data using the condition for \textquotedbl{}Operating\_Airline=Endeavor Air Inc.\textquotedbl{} and \textquotedbl{}FlightDate=2022-04-09\textquotedbl{}.}
\ccLine{\ccLab{Action:}\ccT{FilterDB \{\textquotedbl{}condition\textquotedbl{}:\allowbreak{} \textquotedbl{}Operating\_\allowbreak{}Airline=\allowbreak{}Endeavor Air Inc.\allowbreak{},\allowbreak{} FlightDate=\allowbreak{}2022-04-09\textquotedbl{}\}}}
\ccLine{{\color{ccInk!62}\ccLab{Observation:}Filtering 'Operating\_Airline=Endeavor Air Inc.' returned 0 rows --- value not found in column 'Operating\_Airline'. Example values in 'Operating\_Airline': ['C5', 'G7' [\ldots]}}
\end{ccstep}
\begin{ccstep}{ccGuide}{3}
\begin{ccret}
\ccLine{\ccG{[STEP GUIDANCE retrieved from verified-correct solutions of OTHER questions [\ldots]]}}
\ccLine{\ccG{- [flights/hard, step 4 of a solution to \textquotedbl{}What is the total number of flights operated by Delta Air Lines Inc. on 2022-04-27?\textquotedbl{}]} \ccT{FilterDB \{\textquotedbl{}condition\textquotedbl{}:\allowbreak{} \textquotedbl{}Operating\_\allowbreak{}Airline=\allowbreak{}DL,\allowbreak{} FlightDate=\allowbreak{}2022-04-27\textquotedbl{}\}} \ccG{(reason: The \textquotedbl{}Operating\_Airline\textquotedbl{} column contains values such as airline codes (e.g., 'AA' for American Airlines, 'WN' for Southwest), not full airline names. [\ldots] I will now filter the database for flights where the \textquotedbl{}Operating\_Airline\textquotedbl{} column is 'DL' on 2022-04-27.)}}
\ccLine{\ccG{- [flights/hard, step 3 of a solution to \textquotedbl{}What is the total number of flights operated by Frontier Airlines Inc. on 2022-05-27?\textquotedbl{}]} \ccT{FilterDB \{\textquotedbl{}condition\textquotedbl{}:\allowbreak{} \textquotedbl{}Marketing\_\allowbreak{}Airline\_\allowbreak{}Network=\allowbreak{}F9,\allowbreak{} FlightDate=\allowbreak{}2022-05-27\textquotedbl{}\}} \ccG{(reason: Since \textquotedbl{}Frontier Airlines Inc.\textquotedbl{} is not found in the \textquotedbl{}Operating\_Airline\textquotedbl{} column, I will check the \textquotedbl{}Marketing\_Airline\_Network\textquotedbl{} column, as Frontier Airlines might be listed there under a code [\ldots] I will filter for entries that might represent Frontier Airlines, such as \textquotedbl{}F9\textquotedbl{} (which is known to be Frontier Airlines' code).)}}
\ccLine{\ccG{- [flights/hard, step 4 of a solution to \textquotedbl{}What is the total number of flights operated by Frontier Airlines Inc. on 2022-03-26?\textquotedbl{}]} \ccT{FilterDB \{\textquotedbl{}condition\textquotedbl{}:\allowbreak{} \textquotedbl{}IATA\_\allowbreak{}Code\_\allowbreak{}Marketing\_\allowbreak{}Airline=\allowbreak{}F9,\allowbreak{} FlightDate=\allowbreak{}2022-03-26\textquotedbl{}\}} \ccG{(reason: The \textquotedbl{}Operating\_Airline\textquotedbl{} column contains airline codes (e.g., 'AA' for American Airlines), not full names. [\ldots] I will filter the database for flights where the \textquotedbl{}IATA\_Code\_Marketing\_Airline\textquotedbl{} is \textquotedbl{}F9\textquotedbl{} on 2022-03-26.)}}
\ccLine{\ccG{[end of step guidance]}}
\end{ccret}
\ccLine{\ccLab{Thought:}Since \textquotedbl{}Endeavor Air Inc.\textquotedbl{} is not found in the \textquotedbl{}Operating\_Airline\textquotedbl{} column, and the example values in that column are airline codes (e.g., 'C5', 'G7', 'ZW', 'YV', 'WN', 'YX', '9E', 'AA'), I [\ldots] I will filter the data for flights where the \textquotedbl{}IATA\_Code\_Marketing\_Airline\textquotedbl{} is \textquotedbl{}EV\textquotedbl{} on 2022-04-09, as this column may contain the marketing airline code for Endeavor Air Inc.}
\ccLine{\ccLab{Action:}\ccT{FilterDB \{\textquotedbl{}condition\textquotedbl{}:\allowbreak{} \textquotedbl{}IATA\_\allowbreak{}Code\_\allowbreak{}Marketing\_\allowbreak{}Airline=\allowbreak{}EV,\allowbreak{} FlightDate=\allowbreak{}2022-04-09\textquotedbl{}\}}}
\ccLine{{\color{ccInk!62}\ccLab{Observation:}Filtering 'IATA\_Code\_Marketing\_Airline=EV' returned 0 rows --- value not found in column 'IATA\_Code\_Marketing\_Airline'. Example values in 'IATA\_Code\_Marketing\_Airline' [\ldots]}}
\end{ccstep}
\begin{ccstep}{ccGuide}{4}
\begin{ccret}
\ccLine{\ccG{[STEP GUIDANCE retrieved from verified-correct solutions of OTHER questions [\ldots]]}}
\ccLine{\ccG{- [flights/hard, step 4 of a solution to \textquotedbl{}What is the total number of flights operated by Commutair Aka Champlain Enterprises, Inc. on 2022-01-10?\textquotedbl{}]} \ccT{FilterDB \{\textquotedbl{}condition\textquotedbl{}:\allowbreak{} \textquotedbl{}Operating\_\allowbreak{}Airline=\allowbreak{}C5,\allowbreak{} FlightDate=\allowbreak{}2022-01-10\textquotedbl{}\}} \ccG{(reason: The airline \textquotedbl{}Commutair\textquotedbl{} does not appear in the \textquotedbl{}IATA\_Code\_Marketing\_Airline\textquotedbl{} column either, and the example values show known airline codes such as \textquotedbl{}UA\textquotedbl{}, \textquotedbl{}WN\textquotedbl{}, \textquotedbl{}AA\textquotedbl{}, etc. [\ldots] I will now check if any flights operated by \textquotedbl{}C5\textquotedbl{} (Commutair) exist on 2022-01-10.)}}
\ccLine{\ccG{- [flights/hard, step 3 of a solution to \textquotedbl{}What is the total number of flights operated by JetBlue Airways on 2022-01-04?\textquotedbl{}]} \ccT{FilterDB \{\textquotedbl{}condition\textquotedbl{}:\allowbreak{} \textquotedbl{}IATA\_\allowbreak{}Code\_\allowbreak{}Marketing\_\allowbreak{}Airline=\allowbreak{}B6,\allowbreak{} FlightDate=\allowbreak{}2022-01-04\textquotedbl{}\}} \ccG{(reason: It appears that JetBlue Airways is not represented by \textquotedbl{}JB\textquotedbl{} in the \textquotedbl{}IATA\_Code\_Marketing\_Airline\textquotedbl{} column. [\ldots] I will now verify if flights operated by JetBlue Airways (using IATA code B6) on 2022-01-04 exist.)}}
\ccLine{\ccG{- [flights/hard, step 4 of a solution to \textquotedbl{}What is the total number of flights operated by Air Wisconsin Airlines Corp on 2022-03-28?\textquotedbl{}]} \ccT{FilterDB \{\textquotedbl{}condition\textquotedbl{}:\allowbreak{} \textquotedbl{}\ccGuideT{Airline=\allowbreak{}Air Wisconsin Airlines Corp},\allowbreak{} FlightDate=\allowbreak{}2022-03-28\textquotedbl{}\}} \ccG{(reason: The IATA code \textquotedbl{}W6\textquotedbl{} is also not present in the data. [\ldots] I will check if the \textquotedbl{}Airline\textquotedbl{} column contains \textquotedbl{}Air Wisconsin Airlines Corp\textquotedbl{} or a similar name.)}}
\ccLine{\ccG{[end of step guidance]}}
\end{ccret}
\ccLine{\ccLab{Thought:}Since \textquotedbl{}Endeavor Air Inc.\textquotedbl{} is not found in the \textquotedbl{}IATA\_Code\_Marketing\_Airline\textquotedbl{} or \textquotedbl{}Operating\_Airline\textquotedbl{} columns, and given that the \textquotedbl{}Airline\textquotedbl{} column may contain the full airline name, I should [\ldots] This column likely contains the full airline name, which would make it the most reliable source for matching the airline name.}
\ccLine{\ccLab{Action:}\ccT{FilterDB \{\textquotedbl{}condition\textquotedbl{}:\allowbreak{} \textquotedbl{}\ccGoodT{Airline=\allowbreak{}Endeavor Air Inc.\allowbreak{}},\allowbreak{} FlightDate=\allowbreak{}2022-04-09\textquotedbl{}\}}}
\ccLine{{\color{ccInk!62}\ccLab{Observation:}We have successfully filtered the data (495 rows).}}
\end{ccstep}
\begin{ccstep}{ccGuide}{5}
\begin{ccret}
\ccLine{\ccG{[STEP GUIDANCE retrieved from verified-correct solutions of OTHER questions [\ldots]]}}
\ccLine{\ccG{- [flights/hard, step 3 of a solution to \textquotedbl{}What is the total number of flights operated by Delta Air Lines Inc. on 2022-05-16?\textquotedbl{}]} \ccT{Finish \{\textquotedbl{}answer\textquotedbl{}:\allowbreak{} \textquotedbl{}\textless{}final answer\textgreater{}\textquotedbl{}\}} \ccG{(reason: The filtered data shows \textless{}answer\textgreater{} rows, which means there were \textless{}answer\textgreater{} flights operated by Delta Air Lines Inc. on 2022-05-16. This is the total number of such flights.)}}
\ccLine{\ccG{- [flights/hard, step 3 of a solution to \textquotedbl{}What is the total number of flights operated by Delta Air Lines Inc. on 2022-04-27?\textquotedbl{}]} \ccT{FilterDB \{\textquotedbl{}condition\textquotedbl{}:\allowbreak{} \textquotedbl{}Operating\_\allowbreak{}Airline=\allowbreak{}Delta,\allowbreak{} FlightDate=\allowbreak{}2022-04-27\textquotedbl{}\}} \ccG{(reason: The issue is that the \textquotedbl{}Airline\textquotedbl{} column does not contain \textquotedbl{}Delta Air Lines Inc.\textquotedbl{} as a value. [\ldots] I should check the \textquotedbl{}Operating\_Airline\textquotedbl{} column, which might contain the actual operating airline name, as it could represent Delta Air Lines Inc.)}}
\ccLine{\ccG{- [flights/hard, step 3 of a solution to \textquotedbl{}What is the total number of flights operated by American Airlines Inc. on 2022-06-02?\textquotedbl{}]} \ccT{FilterDB \{\textquotedbl{}condition\textquotedbl{}:\allowbreak{} \textquotedbl{}\ccGuideT{Airline=\allowbreak{}American Airlines Inc.\allowbreak{}},\allowbreak{} FlightDate=\allowbreak{}2022-06-02\textquotedbl{}\}} \ccG{(reason: The error indicates that \textquotedbl{}AA\textquotedbl{} is not found in the \textquotedbl{}Airline\textquotedbl{} column, but the example values show \textquotedbl{}American Airlines Inc.\textquotedbl{} as a valid entry. I should filter based on the full name \textquotedbl{}American Airlines Inc.\textquotedbl{} instead of \textquotedbl{}AA\textquotedbl{} to correctly identify flights operated by American Airlines Inc.)}}
\ccLine{\ccG{[end of step guidance]}}
\end{ccret}
\ccLine{\ccLab{Thought:}The filter for \textquotedbl{}Airline=Endeavor Air Inc., FlightDate=2022-04-09\textquotedbl{} returned 495 rows, which means there were 495 flights operated by Endeavor Air Inc. on that date. This is the total number of such flights.}
\ccLine{\ccLab{Action:}\ccT{Finish \{\textquotedbl{}answer\textquotedbl{}:\allowbreak{} \textquotedbl{}\ccGoodT{495}\textquotedbl{}\}}}
\end{ccstep}
\ccStage{ccGood!90!black}{After training}{attempt of $\pi_1$ in iteration 2, without guidance}{answer \ccT{495},\ \ccGoodT{verified\ $\checkmark$}}
\begin{ccstep}{ccGood!80}{1}
\ccLine{\ccLab{Thought:}To find the total number of flights operated by Endeavor Air Inc. on 2022-04-09, I first need to load the flights database to access the relevant data.}
\ccLine{\ccLab{Action:}\ccT{LoadDB \{\textquotedbl{}DBName\textquotedbl{}:\allowbreak{} \textquotedbl{}flights\textquotedbl{}\}}}
\ccLine{{\color{ccInk!62}\ccLab{Observation:}We have successfully loaded the flights database, including the following columns: FlightDate, Airline, Origin, Dest, Cancelled, Diverted, CRSDepTime, DepTime [\ldots]}}
\end{ccstep}
\begin{ccstep}{ccGood!80}{2}
\ccLine{\ccLab{Thought:}The database now contains the necessary columns, including \textquotedbl{}Airline\textquotedbl{} and \textquotedbl{}FlightDate\textquotedbl{}. [\ldots] The \textquotedbl{}Airline\textquotedbl{} column likely contains the airline name, so I will use that to filter.}
\ccLine{\ccLab{Action:}\ccT{FilterDB \{\textquotedbl{}condition\textquotedbl{}:\allowbreak{} \textquotedbl{}\ccGoodT{Airline=\allowbreak{}Endeavor Air Inc.\allowbreak{}},\allowbreak{} FlightDate=\allowbreak{}2022-04-09\textquotedbl{}\}}}
\ccLine{{\color{ccInk!62}\ccLab{Observation:}We have successfully filtered the data (495 rows).}}
\end{ccstep}
\begin{ccstep}{ccGood!80}{3}
\ccLine{\ccLab{Thought:}The filtered data shows that there are 495 flights operated by Endeavor Air Inc. on 2022-04-09. This is the total number of such flights.}
\ccLine{\ccLab{Action:}\ccT{Finish \{\textquotedbl{}answer\textquotedbl{}:\allowbreak{} \textquotedbl{}\ccGoodT{495}\textquotedbl{}\}}}
\end{ccstep}
\end{cccard}

\begin{cccard}{\textbf{Case 3} (BIRD, database \ccT{video\_games}).\ \ List by name all the games released in the year 2010.\par\vspace{1.5pt}\textbf{External knowledge:} name of the games refers to game\_name; released in the year 2010 refers to release\_year = 2010;\par\vspace{1.5pt}\textbf{Reference query:} \ccT{SELECT T1.\allowbreak{}game\_\allowbreak{}name FROM game AS T1 INNER JOIN game\_\allowbreak{}publisher AS T2 ON T1.\allowbreak{}id =\allowbreak{} T2.\allowbreak{}game\_\allowbreak{}id INNER JOIN game\_\allowbreak{}platform AS T3 ON T2.\allowbreak{}id =\allowbreak{} T3.\allowbreak{}game\_\allowbreak{}publisher\_\allowbreak{}id WHERE T3.\allowbreak{}release\_\allowbreak{}year =\allowbreak{} '2010'}}
\ccStage{ccBad}{Before}{a sample of $\pi_0$ without guidance}{\ccBadT{wrong\ $\times$}}
\begin{ccstep}{ccBad!70}{1}
\ccLine{\ccLab{Thought:}I need to find the names of games released in the year 2010. [\ldots] Then, I will select the \textasciigrave{}game\_name\textasciigrave{} from the \textasciigrave{}game\textasciigrave{} table.}
\ccLine{\ccLab{Action:}\ccT{ExecuteSQL[SELECT g.\allowbreak{}game\_\allowbreak{}name FROM game g JOIN game\_\allowbreak{}platform gp ON \ccBadT{g.\allowbreak{}id =\allowbreak{} gp.\allowbreak{}game\_\allowbreak{}publisher\_\allowbreak{}id} WHERE gp.\allowbreak{}release\_\allowbreak{}year =\allowbreak{} 2010]}}
\ccLine{{\color{ccInk!62}\ccLab{Observation:}[(\textquotedbl{}A.C.E.: Another Century's Episode Portable\textquotedbl{},), ('Dynasty Warriors 5: Xtreme Legends',), ('Fairytale Fights',), ('NES Remix',), ('Donkey Kong 64',), ('Dynasty Warriors [\ldots]}}
\end{ccstep}
\begin{ccstep}{ccBad!70}{2}
\ccLine{\ccLab{Thought:}The query returned the list of games released in 2010, but there are duplicates. To list the games uniquely by name, I need to remove duplicates using DISTINCT.}
\ccLine{\ccLab{Action:}\ccT{ExecuteSQL[SELECT DISTINCT g.\allowbreak{}game\_\allowbreak{}name FROM game g JOIN game\_\allowbreak{}platform gp ON \ccBadT{g.\allowbreak{}id =\allowbreak{} gp.\allowbreak{}game\_\allowbreak{}publisher\_\allowbreak{}id} WHERE gp.\allowbreak{}release\_\allowbreak{}year =\allowbreak{} 2010]}}
\ccLine{{\color{ccInk!62}\ccLab{Observation:}[(\textquotedbl{}A.C.E.: Another Century's Episode Portable\textquotedbl{},), ('Dynasty Warriors 5: Xtreme Legends',), ('Fairytale Fights',), ('NES Remix',), ('Donkey Kong 64',), ('Medal of [\ldots]}}
\end{ccstep}
\begin{ccstep}{ccBad!70}{3}
\ccLine{\ccLab{Thought:}The query successfully returned a list of unique game names released in 2010. This is the final result required by the question.}
\ccLine{\ccLab{Action:}\ccT{Finish[SELECT DISTINCT g.\allowbreak{}game\_\allowbreak{}name FROM game g JOIN game\_\allowbreak{}platform gp ON \ccBadT{g.\allowbreak{}id =\allowbreak{} gp.\allowbreak{}game\_\allowbreak{}publisher\_\allowbreak{}id} WHERE gp.\allowbreak{}release\_\allowbreak{}year =\allowbreak{} 2010]}}
\end{ccstep}
\ccStage{ccGuide!85!black}{Guided attempt}{$\pi_0$ with the retrieved transitions at every step}{\ccGoodT{verified\ $\checkmark$}}
\begin{ccstep}{ccGuide}{1}
\begin{ccret}
\ccLine{\ccG{[STEP GUIDANCE retrieved from verified-correct solutions of OTHER questions that were in a similar situation. These are procedure hints, NOT the answer to this question --- adapt the column names and values to the question you are actually solving.]}}
\ccLine{\ccG{- [video\_games/, step 1 of a solution to \textquotedbl{}Provide the name of games released in 2015.\textquotedbl{}]} \ccT{ExecuteSQL[SELECT g.\allowbreak{}game\_\allowbreak{}name FROM game g JOIN game\_\allowbreak{}platform gp ON g.\allowbreak{}id =\allowbreak{} \ccGuideT{(\allowbreak{}SELECT game\_\allowbreak{}id FROM game\_\allowbreak{}publisher WHERE game\_\allowbreak{}publisher.\allowbreak{}id =\allowbreak{} gp.\allowbreak{}game\_\allowbreak{}publisher\_\allowbreak{}id)} WHERE gp.\allowbreak{}release\_\allowbreak{}year =\allowbreak{} 2015]} \ccG{(reason: To find the names of games released in 2015, I need to join the \textasciigrave{}game\textasciigrave{} table with the \textasciigrave{}game\_platform\textasciigrave{} table using the \textasciigrave{}game\_id\textasciigrave{} and \textasciigrave{}game\_publisher\_id\textasciigrave{} respectively. Then, I will filter the records where the \textasciigrave{}release\_year\textasciigrave{} is 2015 and select only the \textasciigrave{}game\_name\textasciigrave{} from the \textasciigrave{}game\textasciigrave{} table.)}}
\ccLine{\ccG{- [movies\_4/, step 1 of a solution to \textquotedbl{}List the movies released in 1945.\textquotedbl{}]} \ccT{Finish[\textless{}final answer\textgreater{}]} \ccG{(reason: To list the movies released in 1945, I need to query the movie table and filter rows where the release\_date starts with '1945'. The query should return the title of the movies.)}}
\ccLine{\ccG{[end of step guidance]}}
\end{ccret}
\ccLine{\ccLab{Thought:}To list all games released in the year 2010, I need to join the \textasciigrave{}game\textasciigrave{} table with the \textasciigrave{}game\_platform\textasciigrave{} table using the \textasciigrave{}id\textasciigrave{} of the game and the \textasciigrave{}game\_publisher\_id\textasciigrave{} in \textasciigrave{}game\_platform\textasciigrave{}. Then, I will filter the records where the \textasciigrave{}release\_year\textasciigrave{} is 2010 and select only the \textasciigrave{}game\_name\textasciigrave{} from the \textasciigrave{}game\textasciigrave{} table.}
\ccLine{\ccLab{Action:}\ccT{ExecuteSQL[SELECT g.\allowbreak{}game\_\allowbreak{}name FROM game g JOIN game\_\allowbreak{}platform gp ON g.\allowbreak{}id =\allowbreak{} \ccGoodT{(\allowbreak{}SELECT game\_\allowbreak{}id FROM game\_\allowbreak{}publisher WHERE game\_\allowbreak{}publisher.\allowbreak{}id =\allowbreak{} gp.\allowbreak{}game\_\allowbreak{}publisher\_\allowbreak{}id)} WHERE gp.\allowbreak{}release\_\allowbreak{}year =\allowbreak{} 2010]}}
\ccLine{{\color{ccInk!62}\ccLab{Observation:}[('Zumba Fitness',), ('Grease',), ('Babysitting Mama',), ('Greg Hastings Paintball 2',), ('Crafting Mama',), ('Grease',), ('Farmtopia',), ('Learning to Spell',), ('Cats [\ldots]}}
\end{ccstep}
\begin{ccstep}{ccGuide}{2}
\begin{ccret}
\ccLine{\ccG{[STEP GUIDANCE retrieved from verified-correct solutions of OTHER questions [\ldots]]}}
\ccLine{\ccG{- [video\_games/, step 2 of a solution to \textquotedbl{}Provide the name of games released in 2015.\textquotedbl{}]} \ccT{Finish[\textless{}final answer\textgreater{}]} \ccG{(reason: The query successfully retrieved the names of games released in 2015. Although there are duplicates in the result, the data is correct as per the schema and filtering condition. I will finalize the query to return the distinct game names.)}}
\ccLine{\ccG{- [video\_games/, step 2 of a solution to \textquotedbl{}Among the games released in 2004, what is the percentage of games on PSP?\textquotedbl{}]} \ccT{ExecuteSQL[SELECT COUNT(\allowbreak{}*) AS psp\_\allowbreak{}games FROM game\_\allowbreak{}platform gp JOIN platform p ON gp.\allowbreak{}platform\_\allowbreak{}id =\allowbreak{} p.\allowbreak{}id WHERE gp.\allowbreak{}release\_\allowbreak{}year =\allowbreak{} 2004 AND p.\allowbreak{}platform\_\allowbreak{}name =\allowbreak{} 'PSP']} \ccG{(reason: The total number of games released in 2004 is 763. [\ldots] I will query the \textasciigrave{}game\_platform\textasciigrave{} table for entries where \textasciigrave{}release\_year = 2004\textasciigrave{} and the corresponding \textasciigrave{}platform\_name = 'PSP'\textasciigrave{}.)}}
\ccLine{\ccG{[end of step guidance]}}
\end{ccret}
\ccLine{\ccLab{Thought:}The query returned a list of games with duplicates. To provide a clean list of unique game names released in 2010, I should use DISTINCT to eliminate duplicates.}
\ccLine{\ccLab{Action:}\ccT{ExecuteSQL[SELECT DISTINCT g.\allowbreak{}game\_\allowbreak{}name FROM game g JOIN game\_\allowbreak{}platform gp ON g.\allowbreak{}id =\allowbreak{} \ccGoodT{(\allowbreak{}SELECT game\_\allowbreak{}id FROM game\_\allowbreak{}publisher WHERE game\_\allowbreak{}publisher.\allowbreak{}id =\allowbreak{} gp.\allowbreak{}game\_\allowbreak{}publisher\_\allowbreak{}id)} WHERE gp.\allowbreak{}release\_\allowbreak{}year =\allowbreak{} 2010]}}
\ccLine{{\color{ccInk!62}\ccLab{Observation:}[('Zumba Fitness',), ('Grease',), ('Babysitting Mama',), ('Greg Hastings Paintball 2',), ('Crafting Mama',), ('Farmtopia',), ('Learning to Spell',), ('Cats \& Dogs: The [\ldots]}}
\end{ccstep}
\begin{ccstep}{ccGuide}{3}
\begin{ccret}
\ccLine{\ccG{[STEP GUIDANCE retrieved from verified-correct solutions of OTHER questions [\ldots]]}}
\ccLine{\ccG{- [video\_games/, step 2 of a solution to \textquotedbl{}Provide the name of games released in 2015.\textquotedbl{}]} \ccT{Finish[\textless{}final answer\textgreater{}]} \ccG{(reason: The query successfully retrieved the names of games released in 2015. Although there are duplicates in the result, the data is correct as per the schema and filtering condition. I will finalize the query to return the distinct game names.)}}
\ccLine{\ccG{- [video\_games/, step 2 of a solution to \textquotedbl{}Among the games released in 2004, what is the percentage of games on PSP?\textquotedbl{}]} \ccT{ExecuteSQL[SELECT COUNT(\allowbreak{}*) AS psp\_\allowbreak{}games FROM game\_\allowbreak{}platform gp JOIN platform p ON gp.\allowbreak{}platform\_\allowbreak{}id =\allowbreak{} p.\allowbreak{}id WHERE gp.\allowbreak{}release\_\allowbreak{}year =\allowbreak{} 2004 AND p.\allowbreak{}platform\_\allowbreak{}name =\allowbreak{} 'PSP']} \ccG{(reason: The total number of games released in 2004 is 763. [\ldots] I will query the \textasciigrave{}game\_platform\textasciigrave{} table for entries where \textasciigrave{}release\_year = 2004\textasciigrave{} and the corresponding \textasciigrave{}platform\_name = 'PSP'\textasciigrave{}.)}}
\ccLine{\ccG{[end of step guidance]}}
\end{ccret}
\ccLine{\ccLab{Thought:}The query successfully returned a list of distinct game names released in 2010. This is the final answer to the question.}
\ccLine{\ccLab{Action:}\ccT{Finish[SELECT DISTINCT g.\allowbreak{}game\_\allowbreak{}name FROM game g JOIN game\_\allowbreak{}platform gp ON g.\allowbreak{}id =\allowbreak{} \ccGoodT{(\allowbreak{}SELECT game\_\allowbreak{}id FROM game\_\allowbreak{}publisher WHERE game\_\allowbreak{}publisher.\allowbreak{}id =\allowbreak{} gp.\allowbreak{}game\_\allowbreak{}publisher\_\allowbreak{}id)} WHERE gp.\allowbreak{}release\_\allowbreak{}year =\allowbreak{} 2010]}}
\end{ccstep}
\ccStage{ccGood!90!black}{After training}{attempt of $\pi_1$ in iteration 2, without guidance}{\ccGoodT{verified\ $\checkmark$}}
\begin{ccstep}{ccGood!80}{1}
\ccLine{\ccLab{Thought:}To find all games released in the year 2010, I need to join the \textasciigrave{}game\textasciigrave{} table with the \textasciigrave{}game\_platform\textasciigrave{} table using the \textasciigrave{}game\_id\textasciigrave{} and \textasciigrave{}game\_publisher\_id\textasciigrave{} relationships. [\ldots] Then, I will select the \textasciigrave{}game\_name\textasciigrave{} from the \textasciigrave{}game\textasciigrave{} table.}
\ccLine{\ccLab{Action:}\ccT{ExecuteSQL[SELECT DISTINCT g.\allowbreak{}game\_\allowbreak{}name FROM game g JOIN game\_\allowbreak{}platform gp ON g.\allowbreak{}id =\allowbreak{} \ccGoodT{(\allowbreak{}SELECT game\_\allowbreak{}id FROM game\_\allowbreak{}publisher WHERE game\_\allowbreak{}publisher.\allowbreak{}id =\allowbreak{} gp.\allowbreak{}game\_\allowbreak{}publisher\_\allowbreak{}id)} WHERE gp.\allowbreak{}release\_\allowbreak{}year =\allowbreak{} 2010]}}
\ccLine{{\color{ccInk!62}\ccLab{Observation:}[('Zumba Fitness',), ('Grease',), ('Babysitting Mama',), ('Greg Hastings Paintball 2',), ('Crafting Mama',), ('Farmtopia',), ('Learning to Spell',), ('Cats \& Dogs: The [\ldots]}}
\end{ccstep}
\begin{ccstep}{ccGood!80}{2}
\ccLine{\ccLab{Thought:}The query executed successfully and returned the list of games released in the year 2010. The results are already in the desired format, with each game name listed. I can now finalize the answer.}
\ccLine{\ccLab{Action:}\ccT{Finish[SELECT DISTINCT g.\allowbreak{}game\_\allowbreak{}name FROM game g JOIN game\_\allowbreak{}platform gp ON g.\allowbreak{}id =\allowbreak{} \ccGoodT{(\allowbreak{}SELECT game\_\allowbreak{}id FROM game\_\allowbreak{}publisher WHERE game\_\allowbreak{}publisher.\allowbreak{}id =\allowbreak{} gp.\allowbreak{}game\_\allowbreak{}publisher\_\allowbreak{}id)} WHERE gp.\allowbreak{}release\_\allowbreak{}year =\allowbreak{} 2010]}}
\end{ccstep}
\end{cccard}
\endgroup

\end{document}